\documentclass{ieeetj}
\usepackage[T1]{fontenc}
\usepackage{cite}
\usepackage{amsmath,amssymb,amsfonts}
\usepackage{algorithmic}
\usepackage{graphicx,color}
\usepackage{textcomp}
\usepackage{xcolor}
\usepackage{hyperref}
\hypersetup{
    hidelinks,
    pdftitle={Uncertainty-Aware Learning-Based Model Predictive Control for Field Robot Path Following on Snow and Ice},
    pdfauthor={Ilyas Dawoodjee, Wenjie Zhou, Jiayu Li, and Jie Wang}
}
\usepackage{algorithm}
\def\BibTeX{{\rm B\kern-.05em{\sc i\kern-.025em b}\kern-.08em
    T\kern-.1667em\lower.7ex\hbox{E}\kern-.125emX}}
\AtBeginDocument{\definecolor{tmlcncolor}{cmyk}{0.93,0.59,0.15,0.02}\definecolor{NavyBlue}{RGB}{0,86,125}}
\usepackage{tabularx}
\usepackage{multirow}
\usepackage{etoolbox}

\makeatletter
\def\ps@arxivmanuscript{%
  \let\@oddhead\@empty
  \let\@evenhead\@empty
  \def\@oddfoot{\hfil\normalfont\small\thepage\hfil}%
  \let\@evenfoot\@oddfoot
}
\patchcmd{\@maketitle}{\ifx\@revised\@empty}{\ifx\@reviseddate\@empty}{}%
  {\PackageWarning{TFR-arXiv}{Could not correct the revised-date field}}
\patchcmd{\@maketitle}{\else;\ accepted\ \@accepteddate}%
  {\else Accepted\ \@accepteddate}{}%
  {\PackageWarning{TFR-arXiv}{Could not format the acceptance date}}
\makeatother

\def\authorrefmark#1{\ensuremath{^{\textbf{#1}}}}

\begin{document}
\pagestyle{arxivmanuscript}
\accepteddate{18 December 2026}

\title{Uncertainty-Aware Learning-Based Model Predictive Control for Field Robot Path Following on Snow and Ice}

\author{Ilyas Dawoodjee\authorrefmark{1},
Wenjie Zhou\authorrefmark{1},
Jiayu Li\authorrefmark{1},
and Jie Wang\authorrefmark{1}}
\affil{Robot Autonomy Lab, Department of Mechanical Engineering,
University of Manitoba, Winnipeg, MB R3T 5V6, Canada}
\corresp{Corresponding author: Jie Wang (e-mail: \href{mailto:j.wang@umanitoba.ca}{j.wang@umanitoba.ca}).}
\authornote{%
  \fontsize{8.5}{10.5}\selectfont
  \textbf{Author accepted manuscript.}
  Published in \textit{IEEE Transactions on Field Robotics} (2026).
  DOI: \href{https://doi.org/10.1109/TFR.2026.3766845}{\nolinkurl{10.1109/TFR.2026.3766845}}.\endgraf
  \smallskip
  \textcopyright\ 2026 IEEE. Personal use of this material is permitted.
  Permission from IEEE must be obtained for all other uses, in any current or
  future media, including reprinting/republishing this material for advertising
  or promotional purposes, creating new collective works, for resale or
  redistribution to servers or lists, or reuse of any copyrighted component of
  this work in other works.\endgraf
}

\begin{abstract}
Reliable field-robot path following on snow and ice requires accounting for terrain-dependent model mismatch, speed-dependent tracking demands, and lateral excursions under onboard computational constraints. This paper presents a hierarchy combining uncertainty-aware Gaussian process-based feedback-linearized model predictive control (GP-FBLMPC), curvature- and uncertainty-based speed scheduling, and external control Lyapunov function--control barrier function (CLF-CBF) command filtering. GP-induced prediction covariance is propagated over the horizon and incorporated into the MPC objective through a frozen-trajectory trace-gradient correction, which retains the closed-form nominal FBLMPC update while introducing a local first-order penalty on covariance growth. The scheduler adapts forward speed using path curvature and model uncertainty, and the filter modifies the current virtual input to promote convergence and nominal one-step lateral-corridor compliance. Field tests on a differential-drive robot covered predefined and teach-and-repeat paths, increased-speed operation, and a \(176.08~\mathrm{m}\) traversal. In five-run staged comparisons, the uncertainty-aware objective reduced lateral and heading RMSE and maximum absolute errors by \(5.7\%\)--\(29.7\%\) relative to mean-only GP-FBLMPC. At comparable mean commanded speeds, scheduling reduced these metrics by \(30.3\%\)--\(66.7\%\) relative to constant-speed operation. In system-level comparisons on three taught paths, the fused-pose estimates for the full framework showed no strict corridor exceedance on Paths~1 and~2 and a maximum exceedance of \(3.8~\mathrm{mm}\) on Path~3. These results support the proposed hierarchy under the tested snow-and-ice conditions. The external filter provides nominal one-step corridor regulation rather than a robust physical safety guarantee. Project webpage: \href{https://ua-gp-fblmpc.github.io/}{\nolinkurl{ua-gp-fblmpc.github.io}}.
\end{abstract}


\maketitle
\thispagestyle{arxivmanuscript}

\section{INTRODUCTION}
\label{sec:introduction}

\begin{figure*}[!t]
\centering
\includegraphics[width=0.98\textwidth]{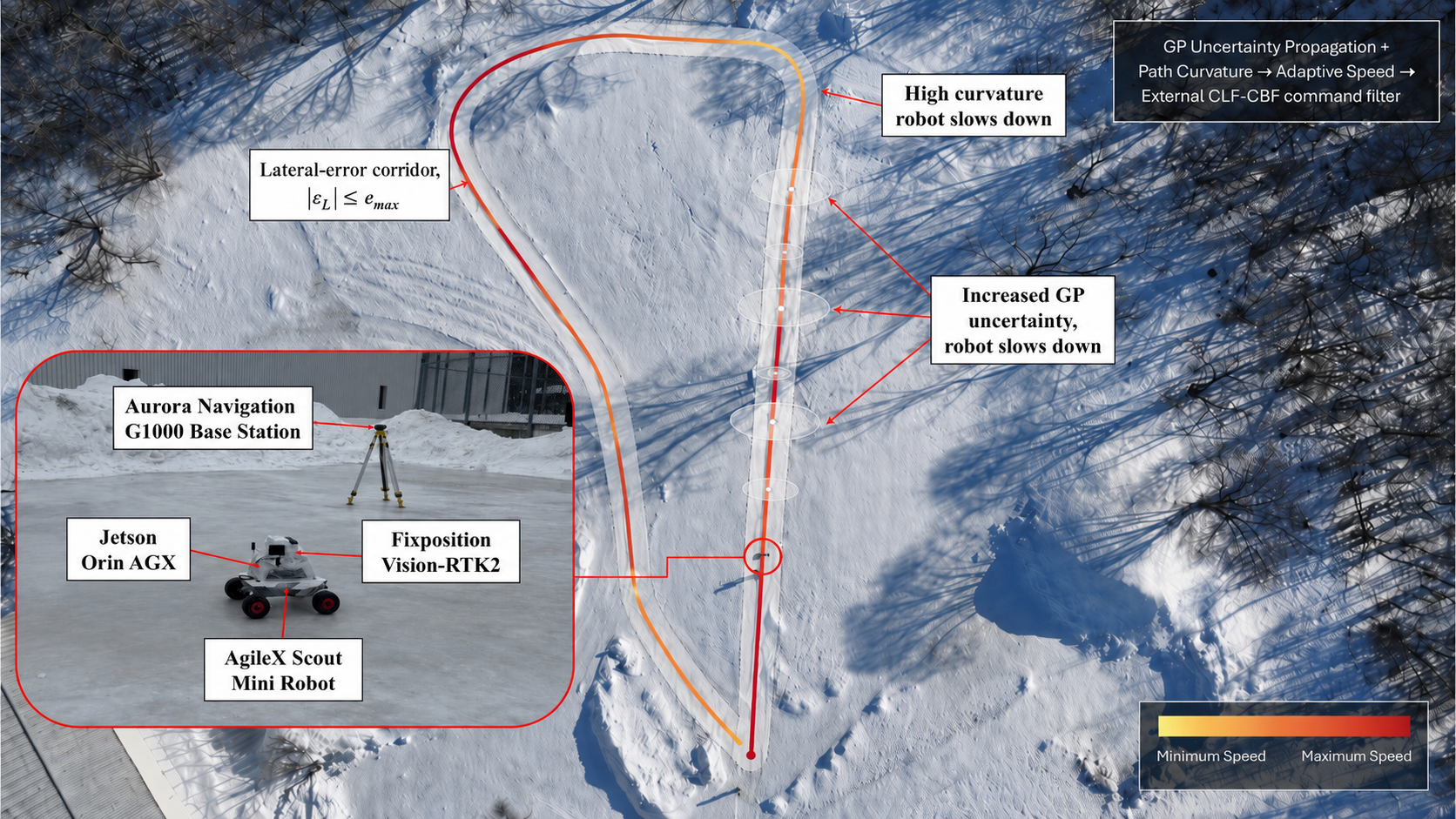}
\caption{Overview of the proposed GP-FBLMPC hierarchy and the outdoor snow-and-ice field setting. The aerial view overlays the reference route and robot traversal, with route color indicating the commanded speed from low to high. Callouts identify high-curvature regions and regions of elevated propagated GP uncertainty, where the scheduler can reduce speed. The semi-transparent band denotes the prescribed lateral-error corridor used by the external CLF-CBF command filter. The inset identifies the AgileX Scout Mini, NVIDIA Jetson AGX Orin onboard computer, Fixposition Vision-RTK2 localization unit, and Aurora Navigation RTK-GNSS base station.}
\label{fig:snow_ice_terrain}
\end{figure*}

Reliable path following is a fundamental requirement for field robots operating in unstructured outdoor environments. Unlike trajectory tracking, which requires a robot to follow a time-parameterized reference, path following regulates the robot toward a geometric path while allowing the traversal rate to vary according to operating conditions \cite{yu2015nonlinear}. This flexibility is essential on low-traction terrain such as snow and ice, where winter field operation introduces changing surface conditions, reduced traction, localization difficulty, and environment variability that can substantially affect autonomous navigation performance \cite{Pomerleau2023,Baril2022}. \hyperref[fig:snow_ice_terrain]{Figure~\ref*{fig:snow_ice_terrain}} illustrates the snow-and-ice path-following setting considered in this work, where the robot must traverse curved and straight path segments while maintaining a prescribed lateral-error corridor. In such settings, the feasibility of accurate path following depends not only on the geometric path error, but also on the interaction among terrain, speed, curvature, and available control authority. The same commanded forward speed and steering input can therefore produce different vehicle responses as local traction changes or the robot enters sharp turns. As a result, path-following performance is governed by a coupled physical problem: the robot must predict its future response, decide how aggressively to move, and correct the applied command when the nominal prediction becomes unreliable.

Similar tracking difficulties arise in agricultural vehicles when wheel or track slip changes the motion produced by a given command. Full-scale farm-vehicle guidance on slippery ground illustrates the value of accounting for sliding during curvature transitions \cite{lenain2006pathtracking}. Recent field studies address wheel-slip disturbances in paddy fields with an observer-based controller \cite{zhang2025composite} and incorporate estimated track slip into predictive path tracking for tillage in hilly wheat fields \cite{liu2026slipaware}. For path following on snow and ice, we use learned residual dynamics to account for terrain-dependent model mismatch and propagate their uncertainty to inform steering and speed decisions.

These requirements make low-traction field path following fundamentally different from path following on structured, high-traction surfaces. In structured environments, a nominal kinematic model may be sufficiently accurate for feedback or predictive control. In snow-and-ice operation, however, robot--terrain interaction is difficult to model a priori, and terrain-dependent disturbances appear as discrepancies between the nominal prediction model and the true robot response \cite{amer2017modelling,meng2023terrainnet,triest2023riskaware,han2024mpc}. For a predictive controller, these discrepancies are especially important because errors do not only affect the current control step; they can accumulate over the prediction horizon and bias the receding-horizon decision \cite{hewing2020learning}. Therefore, a field-deployable path-following controller should not rely solely on nominal predicted tracking error. It should also account for the confidence of the learned model along the predicted path, because a low-error prediction supported by weak model confidence may be less desirable than a slightly more conservative prediction in a better-understood region.

Model predictive control (MPC) is attractive for this setting because it explicitly reasons over future path-following behavior and applies control actions in a receding-horizon manner \cite{mayne2000constrained}. However, direct nonlinear MPC for nonholonomic mobile robots can be computationally demanding, particularly when additional learning, uncertainty, speed adaptation, or constraint-handling mechanisms are included \cite{yu2021model,krinner2024mpcc}. Feedback-linearized MPC (FBLMPC) provides an efficient alternative by using a transformed path-error representation that supports a lightweight predictive control update while preserving the essential vehicle-motion structure \cite{d1995control,fader2020autonomous}. This makes FBLMPC a suitable computational backbone for real-time field operation. Nevertheless, nominal FBLMPC alone does not address the key physical difficulty of low-traction terrain: the robot response varies with local surface conditions, speed, and curvature in ways that are not fully captured by the nominal model.

Learning-based MPC addresses part of this problem by using data-driven residual models to compensate for the mismatch between nominal dynamics and observed robot behavior \cite{ostafew2016learning,brunke2022safe,saviolo2024active}. Gaussian process (GP) regression is particularly useful because it provides both a posterior mean estimate of the residual dynamics and a posterior variance that reflects model confidence \cite{wang2023intuitive,hewing2019cautious}. The GP-FBLMPC framework in \cite{wang2023learning} corrects the nominal prediction with the GP posterior mean while preserving the non-iterative control update. On snow and ice, the uncertainty of that correction can vary along the predicted path and provides additional information for the steering decision.

For predictive control on low-traction terrain, model confidence must be considered over the prediction horizon rather than only at the current step. One-step GP variance is not sufficient because future predicted states are recursively reused inside the MPC horizon \cite{wang2026tutorial}. Exact multi-step GP prediction is generally analytically intractable, and mean-only propagation can lead to overconfident forecasts by discarding uncertainty associated with intermediate predictions \cite{NIPS2002_f3ac63c9,girard2004approximate}. Existing GP-MPC methods have incorporated uncertainty through variance penalties, uncertainty propagation, chance constraints, or extended nonlinear formulations \cite{kocijan2005nonlinear,cao2017gaussian,hewing2019cautious,lahr2023zeroorder,prajapat2024safe,wang2024enhancing}. These methods demonstrate the importance of cautious predictive control, but they often rely on nonlinear or iterative optimization. For field robots, the challenge is therefore to introduce horizon-level uncertainty awareness without sacrificing the computational efficiency needed for onboard real-time control.

Speed selection is equally important because path-following performance on snow and ice is strongly speed-dependent. Higher speed can increase slip, reduce correction time, and amplify lateral and heading errors, especially in high-curvature sections. Conversely, overly conservative fixed-speed operation can unnecessarily reduce traversal efficiency on straight or well-modeled segments. Existing speed-planning and path-following approaches have used online velocity generation, curvature-based speed regulation, and predictive speed planning with curvature or friction preview \cite{gamez2017dynamic,gao2022vehicle,ye2023intelligent,macenski2023regulated}. These methods show that adapting speed to path geometry improves tracking reliability. However, for learning-based field operation, geometry alone is not sufficient. The robot should also slow down when the learned residual model becomes uncertain, because low model confidence indicates that the predicted terrain response is less reliable even if the path geometry itself is not severe.

Even with uncertainty-aware prediction and adaptive speed selection, the command generated at each control step remains based on an approximate nominal model. In outdoor snow-and-ice operation, terrain-induced slip, localization error, actuator delay, and other disturbances can cause the applied motion to deviate from the nominal one-step prediction. A practical controller should therefore be able to correct the current applied command when it conflicts with convergence or lateral-error corridor requirements. Control Lyapunov Function (CLF) and Control Barrier Function (CBF) methods provide a principled way to combine convergence-promoting and set-invariance-inspired conditions \cite{ames2016cbf,ames2019cbf}. These conditions can be embedded directly into the predictive optimization. A modular alternative is an external supervisory filter that modifies only the current command when needed \cite{wabersich2021safety,wu2022safe,wabersich2023datadriven,yin2023shield,so2024train}. In this work, the filter is used as a nominal-model correction mechanism for lateral-error regulation and corridor compliance, not as a formal guarantee of physical safety under all snow-and-ice disturbances.

Directly constrained MPC is an important alternative because actuator, CLF, CBF, robust, or chance constraints can be coordinated with the tracking objective over the prediction horizon, avoiding the loss of joint optimality caused by post-filtering the first unconstrained action. Stability-informed robot MPC, including adaptive CLF-MPC for quadrupedal robots, demonstrates this capability \cite{minniti2022adaptive}. In the present formulation, however, incorporating the GP covariance term, variable-speed inverse map, and barrier conditions directly into the horizon problem would replace the precomputed update with online constrained optimization. We therefore retain the non-iterative GP-FBLMPC backbone and use a low-dimensional current-command filter as an engineering tradeoff. This modular choice neither preserves the unconstrained horizon optimum nor establishes recursive feasibility, and it is not claimed to be universally superior to constrained MPC.

Modern locomotion MPC further demonstrates that contact, switching-time, foothold, and collision constraints can be handled online. Representative examples include whole-body MPC with rigid contacts and online contact-timing optimization \cite{katayama2022whole}, and perceptive nonlinear MPC with foothold-feasibility and terrain-collision constraints \cite{grandia2023perceptive}. These developments motivate future integration, but their models, intermittent contacts, terrain representations, and hardware differ substantially from the differential-drive path-following problem considered here.

We make three contributions to onboard path following on snow and ice.

\begin{enumerate}
    \item We extend the mean-corrected GP-FBLMPC of \cite{wang2023learning} so that propagated GP-induced covariance also informs nominal steering. We propagate the covariance in feedback-linearized path-error coordinates and add a frozen-trajectory trace-gradient correction to the MPC objective. The resulting local approximation retains the closed-form receding-horizon input update.

    \item We integrate the steering update with a scheduler that allocates forward speed along the path using curvature and propagated GP uncertainty. An external CLF-CBF filter selects the first virtual steering command from the intersection of the nominal one-step lateral-corridor and actuator-admissible intervals when that intersection is nonempty, with a soft CLF term that promotes convergence.

    \item We isolate the effects of the uncertainty-aware objective and speed scheduling in staged outdoor comparisons and evaluate the full hierarchy on taught routes. The field evaluation quantifies fused-pose tracking errors, their sensitivity to lateral localization error, and the update-time overruns observed onboard.
\end{enumerate}

The remainder of this paper is organized as follows. \hyperref[sec:methodology]{Section~\ref*{sec:methodology}} presents the controller methodology. \hyperref[sec:implementation]{Section~\ref*{sec:implementation}} describes the real-time implementation and reference-path generation. \hyperref[sec:field-exp]{Section~\ref*{sec:field-exp}} reports the field experiments, and \hyperref[sec:conclusion]{Section~\ref*{sec:conclusion}} concludes the paper.

\section{METHODOLOGY}
\label{sec:methodology}

\begin{figure*}[t]
\centering
\includegraphics[width=0.98\textwidth]{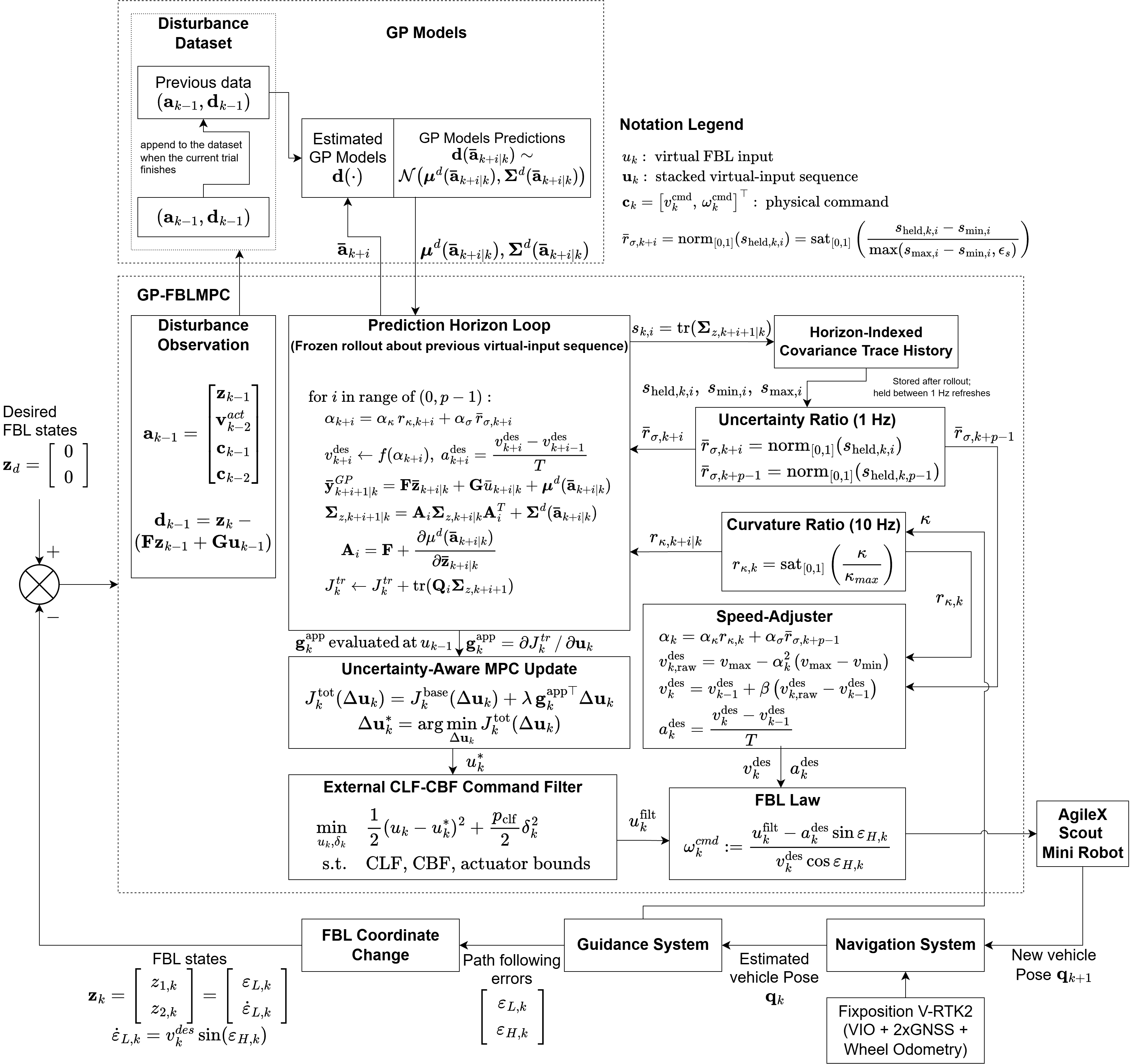}
\caption{Architecture and online signal flow of the proposed hierarchy. The nominal feedback-linearized model and two scalar GP residual models form mean-corrected horizon predictions. The marginal GP covariances are propagated as \(\boldsymbol\Sigma_{z,k+i}\) and enter the closed-form MPC update through \(\mathbf g_k^{\mathrm{app}}\). The scheduler maps \(r_{\kappa,k}\) and \(r_{\sigma,k}\) to \(v_k^{\mathrm{des}}\), and the external CLF-CBF command filter modifies only the current nominal virtual input \(u_k^{\ast}\) before inverse feedback linearization and actuation.}
\label{fig:blockdiagram}
\end{figure*}

The proposed controller is organized as a hierarchical real-time path-following framework, as summarized in \hyperref[fig:blockdiagram]{Figure~\ref*{fig:blockdiagram}}. The nominal receding-horizon layer predicts the feedback-linearized path-error evolution and computes a virtual steering input. The learned residual model then provides both mean correction and predictive uncertainty along the horizon. The propagated uncertainty influences the steering decision through a trace-gradient correction, while the commanded forward speed is scheduled using path curvature and learned-model confidence. Finally, a low-dimensional CLF-CBF filter modifies only the current virtual input when needed to promote convergence and improve nominal lateral-error corridor compliance. This organization separates prediction, speed selection, and applied-command correction while preserving the non-iterative GP-FBLMPC structure required for onboard field deployment.

The remainder of this section derives the four components of the controller. \hyperref[sec:gp-fblmpc]{Section~\ref*{sec:methodology}-\ref*{sec:gp-fblmpc}} reviews the path-following model and the baseline GP-FBLMPC algorithm from \cite{wang2023learning}. \hyperref[sec:uncertainty]{Section~\ref*{sec:methodology}-\ref*{sec:uncertainty}} develops the uncertainty-aware objective via uncertainty propagation. \hyperref[sec:speed-adjuster]{Section~\ref*{sec:methodology}-\ref*{sec:speed-adjuster}} introduces the curvature- and uncertainty-based speed adjuster. \hyperref[sec:external_clfcbf_filter]{Section~\ref*{sec:methodology}-\ref*{sec:external_clfcbf_filter}} describes the external CLF-CBF filtering layer. 

\subsection{PATH-FOLLOWING MODEL AND BASELINE GP-FBLMPC}
\label{sec:gp-fblmpc}

We consider a mobile robot with pose \(\mathbf q_k=[x_k,y_k,\theta_k]^{\top}\in\mathbb R^2\times\mathbb S^1\). Throughout the paper, \(u_k\) denotes the scalar virtual FBL input, whereas \(\mathbf c_k=[v_k^{\mathrm{cmd}},\omega_k^{\mathrm{cmd}}]^{\top}\) denotes the physical forward-speed and yaw-rate command. With sampling period \(0<T\ll1\), the nominal discretized unicycle model is
\begin{equation}
\label{eq:nominal_unicycle}
\mathbf{q}_{k+1}
=
\mathbf{q}_k
+
T
\begin{bmatrix}
\cos\theta_k & 0 \\
\sin\theta_k & 0 \\
0 & 1
\end{bmatrix}
\mathbf c_k .
\end{equation}

\begin{figure}[t]
\centering
\includegraphics[width=0.98\columnwidth]{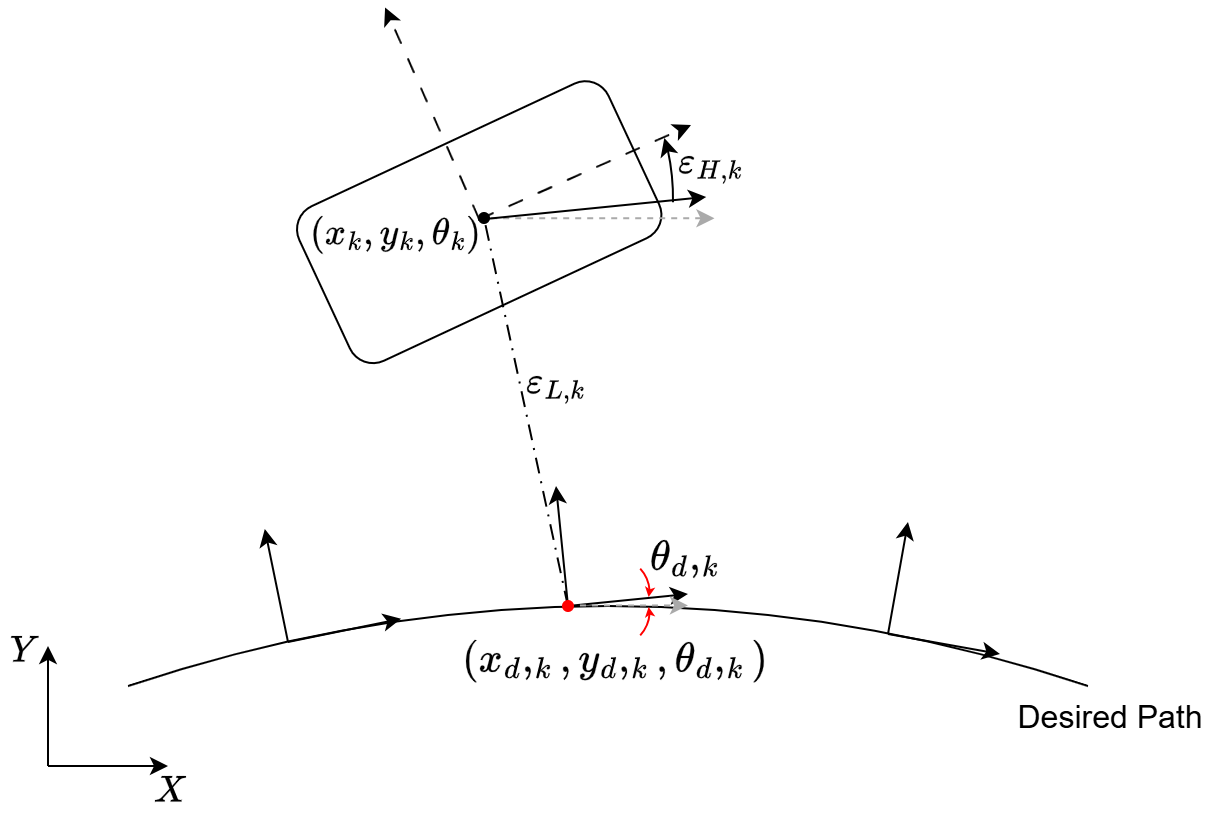}
\caption{Path-error geometry used by the feedback-linearized model. At the closest reference pose \(\mathbf q_{d,k}\), \(\varepsilon_{L,k}\) is the signed displacement of the robot from the local path tangent, measured along its normal, and \(\varepsilon_{H,k}=\theta_k-\theta_{d,k}\) is the wrapped heading difference.}
\label{fig:path_error_geometry}
\end{figure}

The reference path is represented as an ordered sequence of desired poses. At each time step, the guidance system selects the closest reference pose
\(\mathbf q_{d,k}=[x_{d,k},y_{d,k},\theta_{d,k}]^\top\), where \(\theta_{d,k}\) is the local tangent direction of the path. The geometric definition of the path-following errors is illustrated in \hyperref[fig:path_error_geometry]{Figure~\ref*{fig:path_error_geometry}}.

The lateral and heading path-following errors are defined as
\begin{equation}
\varepsilon_{L,k}
=
-(x_k-x_{d,k})\sin(\theta_{d,k})
+
(y_k-y_{d,k})\cos(\theta_{d,k}),
\label{eq:lateral_error}
\end{equation}
\begin{equation}
\varepsilon_{H,k}
=
\theta_k-\theta_{d,k}.
\label{eq:heading_error}
\end{equation}
The heading error is wrapped to the principal angle interval in implementation.

Following the baseline GP-FBLMPC formulation in \cite{wang2023learning}, the local path-aligned error dynamics are approximated as
\begin{equation}
\dot{\varepsilon}_L
=
v_c\sin(\varepsilon_H),
\qquad
\dot{\varepsilon}_H
=
\omega ,
\label{eq:error_dynamics}
\end{equation}
where \(v_c\) is a constant commanded forward speed. Along the prediction horizon, the guidance system repeatedly updates the closest waypoint and recomputes the two errors. Path curvature therefore enters through this reference update and the speed adjuster, rather than as an explicit term in the local FBL dynamics.

The FBL state is defined as
\begin{equation}
\mathbf z =
\begin{bmatrix}
z_1\\
z_2
\end{bmatrix}
=
\begin{bmatrix}
\varepsilon_L\\
\dot{\varepsilon}_L
\end{bmatrix}
=
\begin{bmatrix}
\varepsilon_L\\
v_c\sin(\varepsilon_H)
\end{bmatrix}.
\label{eq:fbl_state}
\end{equation}
With constant commanded forward speed \(v_c\), the virtual FBL input is
\begin{equation}
u
=
v_c\cos(\varepsilon_H)\omega .
\label{eq:virtual_input_def}
\end{equation}
The resulting feedback-linearized dynamics are
\begin{equation}
\label{eq:fbl_cont}
\dot{\mathbf z}
=
\underbrace{
\begin{bmatrix}
0 & 1\\
0 & 0
\end{bmatrix}}_{\mathbf A}
\mathbf z
+
\underbrace{
\begin{bmatrix}
0\\
1
\end{bmatrix}}_{\mathbf B}
u .
\end{equation}
The corresponding physical yaw-rate command is recovered as
\begin{equation}
\label{eq:fbl_inverse}
\omega
=
\frac{u}{v_c\cos(\varepsilon_H)}.
\end{equation}
This inverse feedback-linearization relation is valid when \(v_c\neq0\) and \(\cos(\varepsilon_H)\neq0\), or equivalently when \(\varepsilon_H\in(-\pi/2,\pi/2)\) in the path-following operating region. Discretizing \eqref{eq:fbl_cont} with sample time \(T\) gives
\begin{equation}
\label{eq:fbl_disc}
\mathbf z_{k+1}
=
\underbrace{
\begin{bmatrix}
1 & T\\
0 & 1
\end{bmatrix}}_{\mathbf F}
\mathbf z_k
+
\underbrace{
\begin{bmatrix}
T^2/2\\
T
\end{bmatrix}}_{\mathbf G}
u_k .
\end{equation}

Over a prediction horizon of length \(p\), let
\begin{equation}
\mathbf u_k
\triangleq
\begin{bmatrix}
u_k & u_{k+1} & \cdots & u_{k+p-1}
\end{bmatrix}^{\top}
\label{eq:virtual_input_sequence_def}
\end{equation}
denote the stacked virtual-input sequence. With \(\Delta\mathbf u_k\) denoting its increment and \(\mathbf u_{k-1}\) the previously available sequence, the incremental formulation is
\begin{equation}
\mathbf u_k
=
\Delta\mathbf u_k+\mathbf u_{k-1}.
\label{eq:input_sequence}
\end{equation}
The FBL-state increment is \(\Delta\mathbf z_k=\mathbf z_k-\mathbf z_{k-1}\), and the stacked predicted state is
\begin{equation}
\mathbf y_{k+1}
\triangleq
\begin{bmatrix}
\mathbf z_{k+1}^{\top} &
\mathbf z_{k+2}^{\top} &
\cdots &
\mathbf z_{k+p}^{\top}
\end{bmatrix}^{\top}.
\label{eq:stacked_state_def}
\end{equation}
The corresponding stacked state-increment relation is
\begin{equation}
\mathbf y_{k+1}
=
\mathbf y_k+\Delta\mathbf y_{k+1},
\qquad
\Delta\mathbf y_{k+1}
=
\mathbf L\Delta\mathbf z_k+\mathbf M\Delta\mathbf u_k,
\label{eq:lifted_prediction}
\end{equation}
where
\begin{equation}
\mathbf L
=
\begin{bmatrix}
\mathbf F\\
\mathbf F^2\\
\vdots\\
\mathbf F^p
\end{bmatrix},
\qquad
\mathbf M
=
\begin{bmatrix}
\mathbf G & \mathbf 0 & \cdots & \mathbf 0\\
\mathbf F\mathbf G & \mathbf G & \cdots & \mathbf 0\\
\vdots & \vdots & \ddots & \vdots\\
\mathbf F^{p-1}\mathbf G & \mathbf F^{p-2}\mathbf G & \cdots & \mathbf G
\end{bmatrix}.
\label{eq:lifted_matrices}
\end{equation}

For nominal FBLMPC, the deterministic quadratic objective is
\begin{equation}
J_k^{\mathrm{FBL}}
=
\mathbf y_{k+1}^{\top}\tilde{\mathbf Q}\mathbf y_{k+1}
+
\mathbf u_k^{\top}\mathbf R\mathbf u_k,
\label{eq:nominal_fblmpc_cost}
\end{equation}
where
\(\tilde{\mathbf Q}=\operatorname{blkdiag}(\mathbf Q,\ldots,\mathbf Q,\mathbf P)\in\mathbb R^{2p\times2p}\), \(\mathbf R\in\mathbb R^{p\times p}\), \(\mathbf Q\in\mathbb R^{2\times2}\), and \(\mathbf P\in\mathbb R^{2\times2}\) are positive-definite weighting matrices. The terminal weighting matrix \(\mathbf P\) is obtained from the Discrete Algebraic Riccati Equation (DARE). Substituting \eqref{eq:input_sequence} and \eqref{eq:lifted_prediction} into \eqref{eq:nominal_fblmpc_cost} yields a quadratic objective in \(\Delta\mathbf u_k\).

To account for terrain-dependent model mismatch, GP-FBLMPC augments the nominal prediction with a learned residual. Let \(\mathbf v_k^{\mathrm{act}}=[v_k^{\mathrm{act}},\omega_k^{\mathrm{act}}]^{\top}\) denote the measured velocity. The GP input contains the current FBL state, previous measured velocity, current physical command, and previous physical command:
\begin{equation}
\mathbf a_k
=
\begin{bmatrix}
\mathbf z_k^{\top} &
(\mathbf v_{k-1}^{\mathrm{act}})^{\top} &
\mathbf c_k^{\top} &
\mathbf c_{k-1}^{\top}
\end{bmatrix}^{\top}.
\label{eq:disturbance_input}
\end{equation}
The learning target is the residual between the measured next FBL state and its nominal prediction:
\begin{equation}
\mathbf d_k
=
\mathbf z_{k+1}
-
\left(
\mathbf F\mathbf z_k+\mathbf G u_k
\right).
\label{eq:disturbance_target}
\end{equation}
A GP model is trained from previously collected input--output pairs \((\mathbf a_k,\mathbf d_k)\) such that
\begin{equation}
\mathbf d(\mathbf a)
\sim
\mathcal N
\left(
\boldsymbol\mu^d(\mathbf a),
\boldsymbol\Sigma^d(\mathbf a)
\right).
\label{eq:gp_disturbance_model}
\end{equation}
Under \eqref{eq:fbl_state} and \eqref{eq:disturbance_target}, \(d_1\) is a lateral-displacement residual [m], whereas \(d_2\) is a residual in the velocity-like state \(v\sin(\varepsilon_H)\) [m/s]. Consistent with common independent-output formulations in GP-based learning MPC, two scalar GPs are trained and their marginal variances are propagated as \(\boldsymbol\Sigma^d=\operatorname{diag}(\sigma_{d_1}^2,\sigma_{d_2}^2)\) \cite{hewing2019cautious,brunke2022safe}. Both models use the same input \(\mathbf a\); the diagonal covariance therefore omits conditional cross-covariance rather than asserting physical independence. This approximation supports lightweight marginal-uncertainty propagation within the tested operating envelope. Strongly coupled lateral and yaw slip may instead require a multi-output GP, coregionalization, or full residual-covariance propagation.

Using the GP posterior mean, the GP-corrected one-step FBL prediction is
\begin{equation}
\mathbf z_{k+1}
=
\mathbf F\mathbf z_k
+
\mathbf G u_k
+
\boldsymbol\mu^d(\mathbf a_k).
\label{eq:gp_corrected_prediction}
\end{equation}
During each MPC update, the GP mean residuals are evaluated along the nominal predicted sequence and held fixed within the closed-form control update. Let
\begin{equation}
\boldsymbol\mu^d_{y,k+1}
\triangleq
\begin{bmatrix}
(\boldsymbol\mu^d_{0|k})^{\top} &
(\boldsymbol\mu^d_{1|k})^{\top} &
\cdots &
(\boldsymbol\mu^d_{p-1|k})^{\top}
\end{bmatrix}^{\top}
\label{eq:stacked_gp_mean}
\end{equation}
denote the stacked GP mean residual over the horizon, where \(\boldsymbol\mu^d_{i|k}\) is the GP mean evaluated at the predicted disturbance input for horizon step \(i\). Treating \(\boldsymbol\mu^d_{y,k+1}\) as fixed during the current update, the GP-corrected lifted prediction becomes
\begin{equation}
\mathbf y_{k+1}^{\mathrm{GP}}
=
\mathbf y_k
+
\mathbf L\Delta\mathbf z_k
+
\mathbf M\Delta\mathbf u_k
+
\boldsymbol\mu^d_{y,k+1}.
\label{eq:gp_corrected_lifted_prediction}
\end{equation}

The mean-only GP-FBLMPC objective is then
\begin{equation}
\begin{aligned}
J_k^{\mathrm{base}}(\Delta\mathbf u_k)
={}&
(\mathbf y_{k+1}^{\mathrm{GP}})^{\top}
\tilde{\mathbf Q}
\mathbf y_{k+1}^{\mathrm{GP}} \\
+&
(\Delta\mathbf u_k+\mathbf u_{k-1})^{\top}
\mathbf R
(\Delta\mathbf u_k+\mathbf u_{k-1}).
\end{aligned}
\label{eq:baseline_gp_fblmpc_cost}
\end{equation}
Solving the unconstrained quadratic minimization gives
\begin{equation}
\begin{aligned}
\Delta\mathbf u_k^{\ast}
={}&
-
\left(
\mathbf M^{\top}\tilde{\mathbf Q}\mathbf M+\mathbf R
\right)^{-1}
\\
&\quad
\left[
\mathbf M^{\top}\tilde{\mathbf Q}
\left(
\mathbf y_k+\mathbf L\Delta\mathbf z_k+\boldsymbol\mu^d_{y,k+1}
\right)
+
\mathbf R\mathbf u_{k-1}
\right].
\end{aligned}
\label{eq:delta_u_baseline_gp}
\end{equation}
The optimal sequence is \(\mathbf u_k^{\ast}=\Delta\mathbf u_k^{\ast}+\mathbf u_{k-1}\), and only its first element \(u_k^{\ast}\) is applied. Under constant-speed operation, the corresponding physical command is \(\mathbf c_k=[v_c,\,u_k^{\ast}/(v_c\cos\varepsilon_{H,k})]^{\top}\). This mean-only formulation is the predictive-control backbone used below.

\subsection{UNCERTAINTY-AWARE GP-FBLMPC VIA UNCERTAINTY PROPAGATION}
\label{sec:uncertainty}

The baseline GP-FBLMPC uses the GP posterior mean to correct the predicted path-error evolution, but posterior uncertainty does not influence the receding-horizon decision. This can be limiting on low-traction terrain because input sequences with similar predicted tracking errors may pass through regions with different model confidence. We therefore propagate GP-induced uncertainty through the FBL prediction horizon and penalize the resulting covariance growth.

Let \(\boldsymbol\Sigma_{z,k+i}\in\mathbb R^{2\times2}\) denote the covariance of the predicted FBL state induced by GP residual uncertainty up to horizon step \(i\). The measured state is treated as known at the beginning of the horizon, so
\begin{equation}
\boldsymbol\Sigma_{z,k}=\mathbf 0.
\label{eq:initial_covariance}
\end{equation}
Thus, the propagated covariance represents model uncertainty rather than
localization uncertainty. The effect of this initialization and a direct
localization-covariance extension are discussed in \hyperref[sec:localization_scope]{Section~\ref*{sec:methodology}-\ref*{sec:localization_scope}}.

The uncertainty-aware objective is
\begin{equation}
J_k^{\mathrm{tot}}
=J_k^{\mathrm{base}}+\lambda J_k^{\mathrm{tr}},
\qquad \lambda\geq0,
\label{eq:total_cost_uncertain}
\end{equation}
where \(J_k^{\mathrm{base}}\) is the mean-only objective in \eqref{eq:baseline_gp_fblmpc_cost}, and
\begin{equation}
J_k^{\mathrm{tr}}
=\operatorname{tr}\!\left(
\tilde{\mathbf Q}\boldsymbol\Sigma_{y,k+1}
\right)
\label{eq:trace_cost}
\end{equation}
penalizes the horizon covariance
\begin{equation}
\boldsymbol\Sigma_{y,k+1}
=\operatorname{blkdiag}\!\left(
\boldsymbol\Sigma_{z,k+1},\ldots,
\boldsymbol\Sigma_{z,k+p}
\right).
\label{eq:stacked_covariance}
\end{equation}
The same horizon matrix therefore weights deterministic tracking error and GP-induced state uncertainty. Because the planned virtual-input sequence is deterministic during optimization, no input-covariance term is included. The trace term is a soft, weighted uncertainty surrogate; it does not impose a chance constraint or provide a probabilistic tracking guarantee.

The covariance is propagated with a local first-order approximation. At step \(i\), the GP input has the structure in \eqref{eq:disturbance_input}. Its FBL state component is treated as random, while the velocity proxy and physical command components are evaluated along the nominal rollout. Let \(\boldsymbol\mu_{a,i}\) denote the resulting mean GP input. The residual mean used in the nominal rollout is
\begin{equation}
\boldsymbol\mu_i^d
\approx\boldsymbol\mu^d(\boldsymbol\mu_{a,i}),
\label{eq:gp_mean_eval_uncertain}
\end{equation}
and the corresponding residual covariance is
\begin{equation}
\boldsymbol\Sigma_i^d
\approx\boldsymbol\Sigma^d(\boldsymbol\mu_{a,i}).
\label{eq:gp_cov_eval_uncertain}
\end{equation}
Define the local GP-mean Jacobian and transition matrix as
\begin{equation}
\mathbf J_{a,i}^{(z)}
=\left.
\frac{\partial\boldsymbol\mu^d}{\partial\mathbf z}
\right|_{\mathbf a=\boldsymbol\mu_{a,i}},
\qquad
\mathbf A_i=\mathbf F+\mathbf J_{a,i}^{(z)}.
\label{eq:local_transition_uncertain}
\end{equation}
Linearizing the GP-corrected prediction about the nominal trajectory gives
\begin{equation}
\boldsymbol\Sigma_{z,k+i+1}
\approx
\mathbf A_i\boldsymbol\Sigma_{z,k+i}\mathbf A_i^{\top}
+\boldsymbol\Sigma_i^d,
\quad i=0,\ldots,p-1.
\label{eq:covariance_recursion}
\end{equation}
For the two scalar GPs, \(\boldsymbol\Sigma_i^d\) contains the two marginal residual variances. Their conditional cross-covariance is omitted, subject to the applicability boundary stated in \hyperref[sec:gp-fblmpc]{Section~\ref*{sec:methodology}-\ref*{sec:gp-fblmpc}}. Equation \eqref{eq:covariance_recursion} is a local moment-propagation approximation, not exact multi-step Bayesian GP prediction. It retains recursive covariance growth and the local GP-mean slope, but neglects higher-order moments and the uncertainty of nominal GP-input components other than the FBL state. Starting from \(\boldsymbol\Sigma_{z,k}=\mathbf0\), the recursion preserves positive semidefiniteness when the GP marginal variances are nonnegative.

The trace penalty is nonlinear in the planned sequence because both the GP inputs and the propagated covariance depend on that sequence. Directly minimizing \eqref{eq:total_cost_uncertain} would therefore replace the non-iterative baseline update with an online nonlinear optimization. To retain the closed-form structure, we expand the trace penalty about the previous planned sequence:
\begin{equation}
J_k^{\mathrm{tr}}(\mathbf u_k)
\approx
J_k^{\mathrm{tr}}(\mathbf u_{k-1})
+(\mathbf g_k^{\mathrm{app}})^{\top}\Delta\mathbf u_k,
\label{eq:jtrace_first_order}
\end{equation}
where \(\mathbf g_k^{\mathrm{app}}\) is a frozen-trajectory approximation to
the full local gradient
\begin{equation}
\mathbf g_k^{\mathrm{full}}
=\left.
\frac{\partial J_k^{\mathrm{tr}}}{\partial\mathbf u_k}
\right|_{\mathbf u_k=\mathbf u_{k-1}}
=
\begin{bmatrix}
\dfrac{\partial J_k^{\mathrm{tr}}}{\partial u_k}&
\cdots&
\dfrac{\partial J_k^{\mathrm{tr}}}{\partial u_{k+p-1}}
\end{bmatrix}^{\top}.
\label{eq:trace_gradient_vector}
\end{equation}
The expansion is local: even with the full gradient, the neglected Taylor remainder is second order in \(\Delta\mathbf u_k\) only in a neighborhood where the trace penalty is twice differentiable. Freezing the rollout introduces an additional first-order gradient approximation that will be derived next. Consequently, neither approximation guarantees a global reduction of the nonlinear trace penalty for an arbitrarily large input update.

To expose the approximation, define the full covariance sensitivity \(\mathbf S_{j,i}^{\mathrm{full}}\) and its causal initialization by
\begin{equation}
\mathbf S_{j,i}^{\mathrm{full}}
\triangleq
\frac{\partial\boldsymbol\Sigma_{z,k+i}}{\partial u_{k+j}},
\qquad
\mathbf S_{j,0}^{\mathrm{full}}=\mathbf0,
\qquad
\mathbf S_{j,i}^{\mathrm{full}}=\mathbf0\ \text{for }j\geq i.
\label{eq:full_cov_sensitivity_definition}
\end{equation}
All terms below are evaluated along the nominal horizon generated by the previous sequence. Differentiating \eqref{eq:covariance_recursion} before freezing that trajectory yields the four-term recursion
\begin{equation}
\begin{aligned}
\mathbf S_{j,i+1}^{\mathrm{full}}
={}&
\frac{\partial\mathbf A_i}{\partial u_{k+j}}
\boldsymbol\Sigma_{z,k+i}\mathbf A_i^{\top}
+\mathbf A_i\mathbf S_{j,i}^{\mathrm{full}}\mathbf A_i^{\top}
\\
&+\mathbf A_i\boldsymbol\Sigma_{z,k+i}
\left(\frac{\partial\mathbf A_i}{\partial u_{k+j}}\right)^{\top}
+\frac{\partial\boldsymbol\Sigma_i^d}{\partial u_{k+j}}.
\end{aligned}
\label{eq:full_cov_sensitivity_recursion}
\end{equation}
The first and third terms describe changes in the local transition matrix. Because \(\mathbf A_i\) contains the GP-mean Jacobian, their evaluation requires nominal-trajectory sensitivities and second derivatives of the GP posterior mean. For \(j=i\), the last term contains the direct derivative through the current physical yaw-rate command. For \(j<i\), it also contains indirect derivatives through the predicted FBL state, predicted actual-velocity proxy, and the current and previous physical command components of the later GP input. Componentwise, this dependence is
\begin{equation}
\frac{\partial\sigma_{d_\ell,i}^{2}}{\partial u_{k+j}}
=
\left.
\nabla_{\mathbf a}\sigma_{d_\ell}^{2}(\mathbf a)^{\top}
\right|_{\mathbf a=\boldsymbol\mu_{a,i}}
\frac{\partial\boldsymbol\mu_{a,i}}{\partial u_{k+j}},
\qquad \ell\in\{1,2\}.
\label{eq:full_gp_variance_dependence}
\end{equation}
The GP-input sensitivity contains every state, velocity, and command path by which an earlier virtual input changes a later variance. The frozen approximation below retains only its same-step current-yaw-command component. Consequently, the full calculation requires coupled propagation of nominal trajectory and covariance sensitivities, together with derivatives of the inverse FBL map and the GP-mean Jacobian. Defining
\begin{equation}
\mathbf S_j^{y,\mathrm{full}}
=\operatorname{blkdiag}\!\left(
\mathbf S_{j,1}^{\mathrm{full}},\ldots,
\mathbf S_{j,p}^{\mathrm{full}}
\right),
\label{eq:stacked_full_cov_sensitivity}
\end{equation}
the corresponding full trace-gradient components are
\begin{equation}
g_{k,j}^{\mathrm{full}}
=\operatorname{tr}\!\left(
\tilde{\mathbf Q}\mathbf S_j^{y,\mathrm{full}}
\right),
\qquad j=0,\ldots,p-1.
\label{eq:full_trace_gradient_computation}
\end{equation}

For the implemented approximation, the nominal predicted trajectory and \(\mathbf A_i\) are frozen during differentiation. The state, velocity-proxy, and previous-command components of each GP input are also held fixed, leaving only the direct dependence of the current GP variance on the corresponding virtual input. Thus,
\begin{equation}
\frac{\partial\mathbf A_i}{\partial u_{k+j}}\approx\mathbf0,
\qquad
\frac{\partial\boldsymbol\Sigma_i^d}{\partial u_{k+j}}
\approx\delta_{ij}\mathbf D_i,
\label{eq:frozen_dependencies}
\end{equation}
where \(\delta_{ij}\) is the Kronecker delta and
\(\mathbf D_i=\partial\boldsymbol\Sigma_i^d/\partial u_{k+i}\). The resulting
partial sensitivity is initialized by
\(\mathbf S_{j,0}^{\mathrm{app}}=\mathbf0\) and propagated as
\begin{equation}
\mathbf S_{j,i+1}^{\mathrm{app}}
=\mathbf A_i\mathbf S_{j,i}^{\mathrm{app}}\mathbf A_i^{\top}
+\delta_{ij}\mathbf D_i.
\label{eq:cov_sensitivity_recursion}
\end{equation}
Freezing the nominal trajectory does not freeze the propagated covariance. Each retained derivative \(\mathbf D_i\) is injected at step \(i\) and carried into all later covariance blocks through the local transition matrices. For the diagonal residual covariance,
\begin{equation}
\mathbf D_i
=\operatorname{diag}\!\left(
\frac{\partial\sigma_{d_1,i}^{2}}{\partial u_{k+i}},
\frac{\partial\sigma_{d_2,i}^{2}}{\partial u_{k+i}}
\right).
\label{eq:D_i_diag}
\end{equation}
The GP input contains the physical yaw-rate command rather than the virtual input. Under constant-speed operation, the inverse FBL map gives
\begin{equation}
\frac{\partial\sigma_{d_\ell,i}^{2}}{\partial u_{k+i}}
=
\frac{\partial\sigma_{d_\ell,i}^{2}}
{\partial\omega_{k+i}^{\mathrm{cmd}}}
\frac{1}{v_c\cos(\varepsilon_{H,k+i})},
\qquad \ell\in\{1,2\},
\label{eq:variance_chain_rule_constant_speed}
\end{equation}
whereas the scheduled-speed inverse map gives
\begin{equation}
\frac{\partial\sigma_{d_\ell,i}^{2}}{\partial u_{k+i}}
=
\frac{\partial\sigma_{d_\ell,i}^{2}}
{\partial\omega_{k+i}^{\mathrm{cmd}}}
\frac{1}{v_{k+i}^{\mathrm{des}}\cos(\varepsilon_{H,k+i})},
\qquad \ell\in\{1,2\}.
\label{eq:variance_chain_rule_variable_speed}
\end{equation}
For the latter derivative, the frozen rollout holds \(v_{k+i}^{\mathrm{des}}\), \(a_{k+i}^{\mathrm{des}}\), and \(\varepsilon_{H,k+i}\) fixed. The acceleration term in \eqref{eq:fbl_inverse_variable_speed} is then an additive offset and does not enter this partial derivative. The GP variance derivatives are evaluated analytically at the mean GP input, without finite differences.

The propagated sensitivities are collected over the horizon as
\begin{equation}
\mathbf S_j^{y,\mathrm{app}}
=\operatorname{blkdiag}\!\left(
\mathbf S_{j,1}^{\mathrm{app}},\ldots,
\mathbf S_{j,p}^{\mathrm{app}}\right).
\label{eq:stacked_cov_sensitivity}
\end{equation}
The approximate trace-gradient entries are then
\begin{equation}
\begin{aligned}
g_{k,j}^{\mathrm{app}}
&=\operatorname{tr}\!\left(
\tilde{\mathbf Q}\mathbf S_j^{y,\mathrm{app}}\right),\\
\mathbf g_k^{\mathrm{app}}
&=\begin{bmatrix}g_{k,0}^{\mathrm{app}}&\cdots&g_{k,p-1}^{\mathrm{app}}\end{bmatrix}^{\top}.
\end{aligned}
\label{eq:approx_trace_gradient_compact}
\end{equation}
This is a partial gradient about the frozen nominal rollout, not the exact gradient of the nonlinear multi-step trace penalty. It retains each input's direct influence on its corresponding GP variance and propagates that influence through the local covariance recursion. It omits variations of \(\mathbf A_i\) and the indirect influence of earlier inputs on later GP inputs. For a horizon of \(p\) transitions, the calculation requires \(2p\) scalar GP variance-gradient evaluations, one for each residual GP at each step. All remaining covariance and sensitivity updates involve only \(2\times2\) matrices, allowing the gradient to be accumulated during one nominal rollout.

Dropping the constant term in \eqref{eq:jtrace_first_order} gives the local objective
\begin{equation}
J_k^{\mathrm{tot}}(\Delta\mathbf u_k)
=J_k^{\mathrm{base}}(\Delta\mathbf u_k)
+\lambda(\mathbf g_k^{\mathrm{app}})^{\top}\Delta\mathbf u_k.
\label{eq:linearized_total_cost}
\end{equation}
Differentiating the complete objective, rather than only the trace term, gives
\begin{equation}
\begin{aligned}
\nabla_{\Delta\mathbf u_k}J_k^{\mathrm{tot}}
={}&2\mathbf M^{\top}\tilde{\mathbf Q}
\left(
\mathbf y_k+\mathbf L\Delta\mathbf z_k
+\mathbf M\Delta\mathbf u_k
+\boldsymbol\mu^d_{y,k+1}
\right)\\
&+2\mathbf R(\Delta\mathbf u_k+\mathbf u_{k-1})
+\lambda\mathbf g_k^{\mathrm{app}}.
\end{aligned}
\label{eq:linearized_objective_gradient}
\end{equation}
Setting \eqref{eq:linearized_objective_gradient} to zero yields
\begin{equation}
\begin{aligned}
\Delta\mathbf u_k^{\ast}
={}&-
\left(\mathbf M^{\top}\tilde{\mathbf Q}\mathbf M+\mathbf R\right)^{-1}\\
&\quad\times\Big[
\mathbf M^{\top}\tilde{\mathbf Q}
\big(
\mathbf y_k+\mathbf L\Delta\mathbf z_k
+\boldsymbol\mu^d_{y,k+1}
\big)\\
&\hspace{20mm}
+\mathbf R\mathbf u_{k-1}
+\frac{\lambda}{2}\mathbf g_k^{\mathrm{app}}
\Big].
\end{aligned}
\label{eq:delta_u_uncertainty_final}
\end{equation}
Relative to \eqref{eq:delta_u_baseline_gp}, the only additional term is the trace-gradient correction \(\lambda\mathbf g_k^{\mathrm{app}}/2\). The Hessian is unchanged, and \(\lambda=0\) recovers the mean-only controller. The uncertainty-aware update therefore remains non-iterative and closed form. Premultiplication by the inverse Hessian balances the local uncertainty gradient against the tracking and increment penalties. The correction acts against predicted weighted covariance growth locally, but it is not a monotonicity or closed-loop optimality guarantee for the original nonlinear uncertainty objective.

We evaluated three quantities at recorded operating points. We compared the approximate trace gradient with the gradient from the full four-term differentiation of the adopted covariance recursion in \eqref{eq:full_cov_sensitivity_recursion}, the first-order trace penalty in \eqref{eq:jtrace_first_order} with the rerolled trace penalty, and the closed-form input increment with an offline numerical minimizer of the adopted objective in \eqref{eq:total_cost_uncertain}. For the trace-gradient comparison, we stack the evaluated gradients by operating point and divide the Frobenius norm of their difference by the Frobenius norm of the stacked four-term gradients.

\begin{table}[t]
\caption{Local numerical diagnostics of the approximations used in the uncertainty-aware update. At recorded operating points, the rows compare the frozen-dependency and four-term derivatives of the adopted covariance recursion, the first-order and rerolled trace penalties, and the closed-form and offline numerically minimized input increments. The percentages are empirical relative differences, not uniform approximation bounds.}
\label{tab:approximation_comparison}
\centering
\footnotesize
\renewcommand{\arraystretch}{1.08}
\begin{tabularx}{\columnwidth}{@{}l X c@{}}
\hline
Comparison level & Quantities compared & Relative difference [\%] \\
\hline
Trace gradient
&
\(\mathbf g_k^{\mathrm{app}}\) vs. \(\mathbf g_k^{\mathrm{full}}\)
&
\(24.0\)
\\
Trace penalty
&
\(J_k^{\mathrm{tr}}(\mathbf u_k)\) vs.
\(J_k^{\mathrm{tr}}(\mathbf u_{k-1})+
(\mathbf g_k^{\mathrm{app}})^{\top}\Delta\mathbf u_k\)
&
\(6.5\)
\\
Optimal input increment
&
\(\Delta\mathbf u_k^{\ast,\mathrm{nonlinear}}\) vs.
\(\Delta\mathbf u_k^{\ast,\mathrm{linearized}}\)
&
\(1.5\)
\\
\hline
\end{tabularx}
\end{table}

Table~\ref{tab:approximation_comparison} reports relative differences of \(24.0\%\) for the trace gradient, \(6.5\%\) for the trace penalty, and \(1.5\%\) for the input increment. In these cases, the difference in the gradient was substantially larger than the difference between the resulting closed-form and offline-optimized increments. This is consistent with the quadratic tracking and input terms limiting the effect of the gradient discrepancy on the chosen increment. The diagnostics apply to the evaluated points and the adopted objective.

\subsection{CURVATURE- AND UNCERTAINTY-BASED SPEED ADJUSTER}
\label{sec:speed-adjuster}

The uncertainty-aware objective modifies the steering decision, but low-traction path-following performance also depends strongly on the commanded forward speed. The speed scheduler therefore adapts \(v_k^{\mathrm{cmd}}\) online using two quantities: local path curvature and propagated GP uncertainty. High curvature indicates a geometrically demanding path segment, while high propagated covariance indicates that the learned residual model has low confidence along the predicted path segment. Reducing speed in either case gives the robot more correction time and reduces aggressive motion on snow-and-ice terrain.

Let \(\kappa_k\ge0\) denote the local path curvature at time step \(k\). In implementation, \(\kappa_k\) is estimated geometrically from nearby reference-path points using the Menger-curvature formula. Specifically, at reference-path index \(i\), the Menger-curvature estimate uses the forward three-point stencil at indices \(i\), \(i+10\), and \(i+20\), with the latter two indices clamped to the final reference-path point when necessary. To reduce sensitivity to isolated waypoint discretization artifacts, \(\kappa_{\max}\) is defined as the 95th percentile of the Menger-curvature values computed over all valid stencil locations on the stored reference path, with a minimum value of \(10^{-6}\). The normalized curvature ratio is
\begin{equation}
r_{\kappa,k}
=
\operatorname{sat}_{[0,1]}
\left(
\frac{\kappa_k}{\kappa_{\max}}
\right),
\label{eq:kappa_ratio}
\end{equation}
where \(\operatorname{sat}_{[0,1]}(\cdot)\) clips its argument to the interval \([0,1]\). Thus, \(r_{\kappa,k}=0\) corresponds to a locally straight path segment, while values closer to one indicate path segments with curvature approaching the normalization level \(\kappa_{\max}\).

To incorporate learned-model confidence, the scheduler uses the terminal propagated covariance trace
\begin{equation}
s_k
\triangleq
\operatorname{tr}
\left(
\boldsymbol\Sigma_{z,k+p}
\right).
\label{eq:terminal_uncertainty_trace}
\end{equation}
The terminal covariance is used because it summarizes the accumulated GP-induced uncertainty growth over the prediction horizon. At the beginning of each experimental run, the propagated-covariance history is initialized as an empty sequence and is populated online with the covariance-trace values generated during subsequent GP-FBLMPC updates. The controller stores previously observed values of \(s_k\) and normalizes the current value using the minimum and 95th percentile of the previously observed covariance-trace history. Denoting the historical minimum by \(s_{\min}\) and the historical 95th-percentile upper normalization value by \(s_{\max}\), the normalized propagated-covariance ratio is
\begin{equation}
r_{\sigma,k}
=
\operatorname{sat}_{[0,1]}
\left(
\frac{s_k-s_{\min}}
{\max(s_{\max}-s_{\min},\epsilon_s)}
\right),
\label{eq:uncertainty_ratio}
\end{equation}
where \(\epsilon_s>0\) is a small constant that avoids division by zero. Values outside the historical normalization interval are clipped to zero or one and are incorporated only into subsequent history updates, while the covariance-trace history is reset at the beginning of each experimental run. If GP models are not yet available or less than \(1.0~\mathrm{s}\) of propagated-covariance history has been collected, \(r_{\sigma,k}\) is set to zero and the scheduler falls back to curvature-based speed adjustment. At each control update, the normalization uses only covariance-trace history available before the current command is formed; no future evaluation samples are used to normalize an earlier command.

The curvature and uncertainty ratios are blended into a single scheduling variable
\begin{equation}
\alpha_k
=
\begin{cases}
r_{\kappa,k},
& \text{without GP covariance},\\[1mm]
\alpha_{\kappa}r_{\kappa,k}+\alpha_{\sigma}r_{\sigma,k},
& \text{otherwise},
\end{cases}
\label{eq:alpha_speed}
\end{equation}
where \(\alpha_{\kappa}\ge0\), \(\alpha_{\sigma}\ge0\), and
\begin{equation}
\alpha_{\kappa}+\alpha_{\sigma}=1.
\label{eq:alpha_weight_sum}
\end{equation}
The scalar \(\alpha_k\in[0,1]\) increases when the path becomes more curved or when the propagated GP uncertainty becomes larger.

Given an admissible speed interval
\begin{equation}
v_{\min}
\le
v_k^{\mathrm{des}}
\le
v_{\max},
\label{eq:speed_bounds}
\end{equation}
the raw desired speed is scheduled as
\begin{equation}
v_{k,\mathrm{raw}}^{\mathrm{des}}
=
v_{\max}
-
\alpha_k^2
\left(
v_{\max}-v_{\min}
\right).
\label{eq:vraw_speed}
\end{equation}
The quadratic mapping keeps the commanded speed close to \(v_{\max}\) for small values of \(\alpha_k\), while reducing speed more aggressively as curvature or uncertainty becomes large. To avoid abrupt speed changes, the raw command is filtered by
\begin{equation}
v_k^{\mathrm{des}}
=
v_{k-1}^{\mathrm{des}}
+
\beta
\left(
v_{k,\mathrm{raw}}^{\mathrm{des}}
-
v_{k-1}^{\mathrm{des}}
\right),
\qquad
0<\beta<1,
\label{eq:vdes_filter}
\end{equation}
where \(\beta\) is the smoothing gain. The corresponding desired longitudinal acceleration is
\begin{equation}
a_k^{\mathrm{des}}
=
\frac{
v_k^{\mathrm{des}}
-
v_{k-1}^{\mathrm{des}}
}{T}.
\label{eq:ades_speed}
\end{equation}
For a constant raw-speed command, \eqref{eq:vdes_filter} has pole \(1-\beta\) and the equivalent discrete-time time constant
\begin{equation}
\tau_{\beta}
=
-\frac{T}{\ln(1-\beta)}.
\label{eq:beta_time_constant}
\end{equation}
With \(T=0.1~\mathrm{s}\) and \(\beta=0.4\), \(\tau_{\beta}\approx0.196~\mathrm{s}\). This value was used to attenuate step-like changes in the raw scheduler output while retaining a subsecond response to sustained curvature or uncertainty changes. This pole interpretation supplies a reproducible selection rationale, but it does not replace a closed-loop sensitivity study.

Under variable-speed operation, the inverse feedback-linearization relation must account for the longitudinal acceleration. Since
\[
z_2=v^{\mathrm{des}}\sin(\varepsilon_H),
\]
differentiating \(z_2\) gives
\[
u
=
a^{\mathrm{des}}\sin(\varepsilon_H)
+
v^{\mathrm{des}}\cos(\varepsilon_H)\omega .
\]
Therefore, for a generic virtual input \(\bar u_k\), the physical yaw-rate command is
\begin{equation}
\omega_k^{\mathrm{cmd}}
=
\frac{
\bar u_k
-
a_k^{\mathrm{des}}\sin(\varepsilon_{H,k})
}{
v_k^{\mathrm{des}}\cos(\varepsilon_{H,k})
}.
\label{eq:fbl_inverse_variable_speed}
\end{equation}
Here, \(\bar u_k=u_k^{\ast}\) before external filtering and \(\bar u_k=u_k^{\mathrm{filt}}\) after the CLF-CBF filter introduced in \hyperref[sec:external_clfcbf_filter]{Section~\ref*{sec:methodology}-\ref*{sec:external_clfcbf_filter}}. Equation~\eqref{eq:fbl_inverse_variable_speed} reduces to the constant-speed inverse relation \eqref{eq:fbl_inverse} when \(a_k^{\mathrm{des}}=0\) and \(v_k^{\mathrm{des}}=v_c\). The physical command sent to the robot is then
\begin{equation}
\mathbf c_k
=
\begin{bmatrix}
v_k^{\mathrm{des}}\\
\omega_k^{\mathrm{cmd}}
\end{bmatrix}.
\label{eq:physical_command_variable_speed}
\end{equation}

The same scheduling principle is used inside the prediction horizon when variable-speed operation is enabled. At each predicted step, the local path curvature is evaluated at the predicted path location and combined with the most recently available normalized propagated-covariance ratio. The corresponding horizon-dependent desired speed is then used to form the predicted physical command \(\mathbf{c}_{k+i}\) for the GP disturbance input. The scheduler is evaluated in a single forward pass; no fixed-point iteration is performed between speed scheduling and covariance propagation.

This speed-adjustment mechanism complements the uncertainty-aware steering objective. The MPC layer biases the virtual-input update away from directions that increase propagated covariance, while the speed scheduler reduces traversal speed when the path geometry or learned-model confidence suggests that more cautious motion is needed. Thus, the controller adapts both heading correction and traversal speed without introducing a separate nonlinear speed-optimization layer.

\subsection{EXTERNAL CLF-CBF FILTERING}
\label{sec:external_clfcbf_filter}

GP-FBLMPC computes a nominal virtual input over the prediction horizon, but slip, localization error, and actuator delay can make the applied one-step response differ from that prediction. The external CLF-CBF layer therefore modifies the current virtual input to promote convergence and nominal lateral-corridor compliance while preserving the closed-form horizon update.

With the speed scheduler active, the FBL state used by the filter is
\begin{equation}
\mathbf z_k
=
\begin{bmatrix}
z_{1,k}\\
z_{2,k}
\end{bmatrix}
=
\begin{bmatrix}
\varepsilon_{L,k}\\
v_k^{\mathrm{des}}\sin(\varepsilon_{H,k})
\end{bmatrix}.
\label{eq:clfcbf_state}
\end{equation}
Using the one-step FBL dynamics
\begin{equation}
\mathbf z_{k+1}
=
\mathbf F\mathbf z_k+\mathbf G u_k,
\label{eq:one_step_filter_dynamics}
\end{equation}
the filter takes the nominal virtual input \(u_k^{\ast}\) from GP-FBLMPC and computes a corrected virtual input \(u_k^{\mathrm{filt}}\). The corrected input is chosen to remain close to \(u_k^{\ast}\), promote a discrete-time CLF decrease condition, and satisfy a nominal lateral-error corridor condition whenever feasible.

\subsubsection{Discrete-Time Soft CLF Condition}

To promote convergence of the path-following error state, define the quadratic discrete-time Lyapunov candidate
\begin{equation}
V(\mathbf z_k)
=
\mathbf z_k^{\top}\mathbf P\mathbf z_k,
\label{eq:clf_candidate}
\end{equation}
where \(\mathbf P\succ0\) is the same terminal-weighting matrix used in the MPC design. The soft exponential CLF condition is
\begin{equation}
V(\mathbf z_{k+1})
\le
(1-\rho)V(\mathbf z_k)
+
\delta_k,
\qquad
0<\rho<1,
\qquad
\delta_k\ge0,
\label{eq:soft_clf_condition}
\end{equation}
where \(\rho\) is the prescribed decrease rate. The nonnegative slack \(\delta_k\) permits temporary violation when strict decrease conflicts with the corridor or actuator limits; the CLF is therefore convergence-promoting rather than a formal closed-loop stability certificate.

Substituting \eqref{eq:one_step_filter_dynamics} into \eqref{eq:soft_clf_condition} gives
\begin{equation}
(\mathbf F\mathbf z_k+\mathbf G u_k)^{\top}
\mathbf P
(\mathbf F\mathbf z_k+\mathbf G u_k)
\le
(1-\rho)\mathbf z_k^{\top}\mathbf P\mathbf z_k
+
\delta_k.
\label{eq:clf_expanded_start}
\end{equation}
Expanding the quadratic form yields
\begin{equation}
a u_k^2+b u_k+c
\le
\delta_k,
\label{eq:clf_quadratic_constraint}
\end{equation}
where
\begin{align}
a
&\triangleq
\mathbf G^{\top}\mathbf P\mathbf G,
\label{eq:clf_a}\\
b
&\triangleq
2\mathbf z_k^{\top}\mathbf F^{\top}\mathbf P\mathbf G,
\label{eq:clf_b}\\
c
&\triangleq
\mathbf z_k^{\top}
\left(
\mathbf F^{\top}\mathbf P\mathbf F
-
(1-\rho)\mathbf P
\right)
\mathbf z_k .
\label{eq:clf_c}
\end{align}

\subsubsection{Discrete-Time Hard CBF Condition}

The lateral-error corridor is imposed by requiring
\begin{equation}
|\varepsilon_{L,k}|
\le
e_{\max}.
\label{eq:cbf_tube_constraint}
\end{equation}
Since \(z_{1,k}=\varepsilon_{L,k}\), the nominal safe set is
\begin{equation}
\mathcal S
=
\left\{
\mathbf z\in\mathbb R^2:
|z_1|\le e_{\max}
\right\}.
\label{eq:cbf_safe_set}
\end{equation}
Define the two barrier functions
\begin{align}
h_1(\mathbf z_k)
&\triangleq
e_{\max}-z_{1,k},
\label{eq:cbf_h1_def}\\
h_2(\mathbf z_k)
&\triangleq
e_{\max}+z_{1,k}.
\label{eq:cbf_h2_def}
\end{align}
The discrete-time exponential CBF conditions are
\begin{align}
h_1(\mathbf z_{k+1})
&\ge
(1-\gamma)h_1(\mathbf z_k),
\label{eq:cbf_h1_cond}\\
h_2(\mathbf z_{k+1})
&\ge
(1-\gamma)h_2(\mathbf z_k),
\label{eq:cbf_h2_cond}
\end{align}
where \(0<\gamma<1\). When feasible and evaluated on the nominal one-step FBL model, these inequalities impose a discrete-time forward-invariance condition on the lateral-error corridor. Equivalently, these conditions can be written as
\begin{equation}
h_i(\mathbf z_{k+1})-h_i(\mathbf z_k)
\ge
-\gamma h_i(\mathbf z_k),
\qquad i\in\{1,2\},
\label{eq:dt_cbf_difference_form}
\end{equation}
which is the discrete-time counterpart of an exponential CBF condition. Since \(0<\gamma<1\), if \(h_i(\mathbf z_k)\ge0\), then \(h_i(\mathbf z_{k+1})\ge0\). Therefore, when feasible and enforced at each control step under the nominal one-step FBL model, the lateral-error corridor is forward invariant.

Using the first component of \eqref{eq:one_step_filter_dynamics},
\begin{equation}
z_{1,k+1}
=
z_{1,k}
+
Tz_{2,k}
+
\frac{T^2}{2}u_k,
\label{eq:z1_discrete_update}
\end{equation}
the right-boundary condition \eqref{eq:cbf_h1_cond} gives the upper bound
\begin{equation}
u_k
\le
u_{k,\max}^{\mathrm{cbf}}
\triangleq
\frac{2}{T^2}
\left[
\gamma(e_{\max}-z_{1,k})
-
Tz_{2,k}
\right].
\label{eq:cbf_umax}
\end{equation}
Similarly, the left-boundary condition \eqref{eq:cbf_h2_cond} gives the lower bound
\begin{equation}
u_k
\ge
u_{k,\min}^{\mathrm{cbf}}
\triangleq
-
\frac{2}{T^2}
\left[
\gamma(e_{\max}+z_{1,k})
+
Tz_{2,k}
\right].
\label{eq:cbf_umin}
\end{equation}
Therefore, the hard CBF constraint is equivalent to the interval condition
\begin{equation}
u_{k,\min}^{\mathrm{cbf}}
\le
u_k
\le
u_{k,\max}^{\mathrm{cbf}}.
\label{eq:cbf_interval_constraint}
\end{equation}

\subsubsection{Actuator-Admissible Virtual-Input Interval}

The physical actuator limit is imposed on the yaw rate rather than directly on the virtual input. Let
\begin{equation}
-\omega_{\max}
\le
\omega_k^{\mathrm{cmd}}
\le
\omega_{\max}
\label{eq:yaw_rate_limit}
\end{equation}
be the yaw-rate limit. Using the variable-speed inverse relation \eqref{eq:fbl_inverse_variable_speed}, this physical yaw-rate constraint is converted into the virtual-input interval
\begin{equation}
u_{k,\min}^{\omega}
=
a_k^{\mathrm{des}}\sin(\varepsilon_{H,k})
-
v_k^{\mathrm{des}}\cos(\varepsilon_{H,k})\omega_{\max},
\label{eq:u_min_yaw_limit}
\end{equation}
\begin{equation}
u_{k,\max}^{\omega}
=
a_k^{\mathrm{des}}\sin(\varepsilon_{H,k})
+
v_k^{\mathrm{des}}\cos(\varepsilon_{H,k})\omega_{\max}.
\label{eq:u_max_yaw_limit}
\end{equation}
These bounds reduce to the constant-speed virtual-input limits when \(a_k^{\mathrm{des}}=0\) and \(v_k^{\mathrm{des}}=v_c\).

The admissible virtual-input interval used by the filter is the intersection of the CBF interval and the actuator-induced interval:
\begin{equation}
u_{k,\min}^{\mathrm{adm}}
=
\max
\left(
u_{k,\min}^{\mathrm{cbf}},
u_{k,\min}^{\omega}
\right),
\label{eq:u_min_admissible}
\end{equation}
\begin{equation}
u_{k,\max}^{\mathrm{adm}}
=
\min
\left(
u_{k,\max}^{\mathrm{cbf}},
u_{k,\max}^{\omega}
\right).
\label{eq:u_max_admissible}
\end{equation}
If this intersection is empty, the actuator-induced interval is prioritized and the filtered command is projected onto \([u_{k,\min}^{\omega},u_{k,\max}^{\omega}]\). In that fallback mode, the nominal CBF corridor condition is not enforced. The controller therefore remains actuator admissible but cannot claim one-step corridor invariance. Empty intersection is an explicit loss-of-corridor-feasibility event, not ordinary CBF activation.

\subsubsection{Combined CLF-CBF Filter}

When the admissible interval is nonempty, the filtered virtual input is obtained from the following convex quadratically constrained quadratic program (QCQP) in \((u_k,\delta_k)\):
\begin{equation}
\begin{aligned}
\min_{u_k,\delta_k}\quad
&
\frac{1}{2}
\left(
u_k-u_k^{\ast}
\right)^2
+
\frac{p_{\mathrm{clf}}}{2}\delta_k^2
\\
\text{s.t.}\quad
&
a u_k^2+b u_k+c
\le
\delta_k,
\\
&
\delta_k\ge0,
\\
&
u_{k,\min}^{\mathrm{adm}}
\le
u_k
\le
u_{k,\max}^{\mathrm{adm}}.
\end{aligned}
\label{eq:clf_cbf_qcqp}
\end{equation}
The first term keeps the filtered input close to the nominal GP-FBLMPC action, while \(p_{\mathrm{clf}}>0\) weights relaxation of the CLF condition. Larger values penalize CLF violation more strongly, although the numerical value is meaningful only with the state, input, and CLF scaling used in the implementation. For a fixed \(u_k\), the smallest feasible slack is
\begin{equation}
\delta_k^\star(u_k)
=
\max\left(0,\;a u_k^2+b u_k+c\right).
\label{eq:clf_slack_elimination}
\end{equation}
Consequently, \eqref{eq:clf_cbf_qcqp} can be reduced to the bounded one-dimensional convex problem
\begin{equation}
\begin{aligned}
\min_{u_k\in[u_{k,\min}^{\mathrm{adm}},\,u_{k,\max}^{\mathrm{adm}}]}
\quad &
\frac{1}{2}(u_k-u_k^\ast)^2 \\
&+
\frac{p_{\mathrm{clf}}}{2}
\left[
\max\!\left(0,\;a u_k^2+b u_k+c\right)
\right]^2 .
\end{aligned}
\label{eq:clf_cbf_reduced_1d}
\end{equation}
Thus, the two-variable QCQP is implemented as a scalar routine. Admissible boundary, projected-nominal, and analytically obtained feasible or stationary candidates are evaluated, and the candidate with minimum reduced objective is selected. If the CBF and actuator intervals do not intersect, the midpoint of the CBF interval is projected onto the actuator interval as the fallback input. No additional slack scaling is applied; \(\delta_k\) is the positive CLF residual in \eqref{eq:clf_slack_elimination}.

The resulting input \(u_k^{\mathrm{filt}}\) replaces \(u_k^{\ast}\) only at the current step and is converted to the physical yaw-rate command through \eqref{eq:fbl_inverse_variable_speed}. This filter is a nominal one-step corridor-compliance mechanism, not a robust physical safety guarantee; its effect depends on the local FBL model, localization estimate, and a nonempty CBF-actuator intersection. Moreover, \eqref{eq:cbf_safe_set} constrains only lateral error. Heading error enters indirectly through \(z_{2,k}=v_k^{\mathrm{des}}\sin(\varepsilon_{H,k})\) and the inverse FBL map but remains unconstrained. A command can therefore satisfy the nominal lateral condition while heading error is large, particularly at high speed or curvature, so the filter is not a complete path-tracking or vehicle-stability certificate.

\subsection{OPERATING ASSUMPTIONS AND SCOPE}
\label{sec:methodology_assumptions}

The proposed formulation relies on several operating assumptions. The commanded forward speed is bounded away from zero, and the heading error remains within the feedback-linearization region where \(\cos(\varepsilon_H)\neq0\). The current localization estimate is treated as known at the beginning of each MPC update, so the propagated covariance represents GP-induced prediction uncertainty rather than localization uncertainty. Separate scalar GPs yield a diagonal residual covariance and omit conditional cross-output covariance. The uncertainty-gradient term is a frozen-trajectory partial gradient that neglects higher-order dependencies in exchange for preserving the closed-form GP-FBLMPC update. Finally, the CLF-CBF filter enforces nominal one-step corridor conditions only when the intersection between the CBF interval and the actuator-admissible interval is nonempty. These assumptions are consistent with the intended role of the controller as a real-time field-deployable path-following framework rather than a formal robust safety certificate for all snow-and-ice disturbances.

\subsection{LOCALIZATION OBSERVABILITY AND COVARIANCE SCOPE}
\label{sec:localization_scope}

The path-error state is observable from the fused pose estimate and the stored reference path under the local closest-waypoint association. Specifically, \(\varepsilon_{L,k}\) and \(\varepsilon_{H,k}\) are algebraic functions of \((x_k,y_k,\theta_k)\) and the selected reference pose, while \(z_{2,k}=v_k^{\mathrm{des}}\sin(\varepsilon_{H,k})\) is constructed from the commanded speed and measured heading error rather than estimated as an independent state. This construction does not remove localization uncertainty: position or heading error directly perturbs the FBL state used by both the MPC and external filter.

If the localization system supplies the pose covariance
\(\boldsymbol\Sigma_{q,k}\), a first-order mapping can initialize the FBL-state covariance. Holding the selected reference pose and \(v_k^{\mathrm{des}}\) fixed during the local linearization gives
\begin{equation}
\mathbf J_{zq,k}
=
\frac{\partial\mathbf z_k}{\partial\mathbf q_k}
=
\begin{bmatrix}
-\sin\theta_{d,k} & \cos\theta_{d,k} & 0\\
0 & 0 & v_k^{\mathrm{des}}\cos(\varepsilon_{H,k})
\end{bmatrix},
\label{eq:localization_jacobian}
\end{equation}
and hence
\begin{equation}
\boldsymbol\Sigma_{z,k}^{\mathrm{loc}}
\approx
\mathbf J_{zq,k}
\boldsymbol\Sigma_{q,k}
\mathbf J_{zq,k}^{\top}.
\label{eq:localization_covariance_mapping}
\end{equation}
One extension is to initialize \eqref{eq:initial_covariance} with
\(\boldsymbol\Sigma_{z,k}^{\mathrm{loc}}\) and propagate it together with GP residual covariance. Reference-index switching, correlated localization/model errors, and time correlation in the fused estimate would require a more careful uncertainty model or sampling-based propagation. Because the experiments did not incorporate \(\boldsymbol\Sigma_{q,k}\), the reported covariance bands and uncertainty penalties are conditional on the pose estimate and must not be interpreted as total state uncertainty.

\section{IMPLEMENTATION}
\label{sec:implementation}

This section presents the online data flow, numerical implementation, parameter choices, GP training protocol, and reference-path construction used in the field experiments.

\subsection{ONBOARD CONTROLLER IMPLEMENTATION}
\label{sec:overallcontroller}

The controller runs as a \(10~\mathrm{Hz}\) receding-horizon loop. Each cycle updates the path errors and FBL state, evaluates the GP-corrected horizon and propagated covariance, computes the nominal virtual-input sequence, filters its first element, and converts the result to a physical yaw-rate command. The notation distinguishes the virtual input \(u_k\), filtered input \(u_k^{\mathrm{filt}}\), and physical command \(\mathbf c_k=[v_k^{\mathrm{cmd}},\omega_k^{\mathrm{cmd}}]^{\top}\), because GP inputs contain physical commands whereas the MPC update is performed in virtual-input coordinates.

At the beginning of each control cycle, the current robot pose \(\mathbf{q}_k=[x_k,y_k,\theta_k]^\top\) is obtained from the localization system. The reference path is stored as an ordered waypoint sequence in the global frame. To avoid a full-path nearest-neighbor search at every time step, the closest-waypoint search is restricted to a local index window around the closest waypoint found at the previous control cycle,
\begin{equation}
\mathcal{I}_k =
\left[
n_{k-1}-n_b,\,
n_{k-1}+n_a
\right],
\label{eq:implementation_search_window}
\end{equation}
where \(n_a=20\) and \(n_b=10\). The search interval is clipped at the beginning and end of the stored path. The waypoint that minimizes the Euclidean distance to the current robot position is selected as the current reference pose. The lateral and heading errors are then computed using \eqref{eq:lateral_error}--\eqref{eq:heading_error}, and the heading error is wrapped to the principal angle interval.

The desired speed is computed before constructing the variable-speed FBL state in \eqref{eq:clfcbf_state}. The same closest-waypoint procedure is used inside the horizon: from the current closest index, the predicted pose is propagated with the nominal unicycle model, the reference waypoint is updated locally, and the two path errors are recomputed at each step.

The disturbance dataset is updated using the applied command from the previous sampling interval. Specifically, after \(\mathbf{z}_k\) is available, the residual associated with the previous transition is computed as
\begin{equation}
\mathbf{d}_{k-1}
=
\mathbf{z}_{k}
-
\left(
\mathbf{F}\mathbf{z}_{k-1}
+
\mathbf{G}u_{k-1}^{\mathrm{filt}}
\right).
\label{eq:implementation_residual_update}
\end{equation}
The corresponding GP input is constructed using the same structure as \eqref{eq:disturbance_input},
\begin{equation}
\mathbf{a}_{k-1}
=
\left[
\mathbf{z}_{k-1}^{\top},
\left(\mathbf{v}_{k-2}^{\mathrm{act}}\right)^{\top},
\mathbf{c}_{k-1}^{\top},
\mathbf{c}_{k-2}^{\top}
\right]^{\top}.
\label{eq:implementation_gp_input_update}
\end{equation}
The pair \((\mathbf{a}_{k-1},\mathbf{d}_{k-1})\) is appended to the logged disturbance dataset. In the experiments reported in this paper, the GP models used during a given run are fixed during that run; newly logged data are saved for subsequent training or evaluation rather than being used to retrain the GP inside the \(10~\mathrm{Hz}\) control loop. This keeps the online computation predictable and separates GP prediction from GP training. When trained GP models are not yet available, the GP mean correction is disabled and the uncertainty ratio in the speed scheduler is set to zero, so the controller falls back to the nominal or curvature-based implementation.

For the MPC update, the lifted system matrices \(\mathbf{L}\) and \(\mathbf{M}\), the terminal-weighted matrix \(\tilde{\mathbf{Q}}\), and the inverse of the quadratic Hessian
\begin{equation}
\mathbf{H}^{-1}
=
\left(
\mathbf{M}^{\top}\tilde{\mathbf{Q}}\mathbf{M}
+
\mathbf{R}
\right)^{-1}
\label{eq:implementation_hessian_inverse}
\end{equation}
are precomputed. During each control cycle, the online computation therefore consists mainly of horizon rollout, GP mean and variance evaluation, covariance propagation, trace-gradient accumulation, and multiplication by the precomputed inverse matrix. The GP posterior mean, posterior covariance, and analytic predictive-variance derivatives are evaluated at the predicted GP inputs along the horizon. No finite-difference approximation is used for the variance-gradient term.

The curvature- and uncertainty-based speed scheduler is evaluated at the current step and along the prediction horizon. The normalized curvature ratio is computed from the local reference-path geometry. The normalized uncertainty ratio is based on the terminal propagated covariance trace from the horizon rollout and is refreshed at \(1~\mathrm{Hz}\). Between refreshes, the most recently available uncertainty ratio is held constant. This prevents rapid speed oscillations caused by short-term covariance fluctuations while still allowing the speed scheduler to respond to persistent increases in learned-model uncertainty.

Only the first nominal virtual input is passed to the filter. Although \eqref{eq:clf_cbf_qcqp} is a convex QCQP in \((u_k,\delta_k)\), the implementation eliminates \(\delta_k\) through \eqref{eq:clf_slack_elimination} and solves the bounded scalar problem \eqref{eq:clf_cbf_reduced_1d}. If the CBF and actuator intervals do not intersect, the actuator interval is prioritized and nominal corridor feasibility is lost for that update. The physical command is \(\mathbf c_k=[v_k^{\mathrm{des}},\omega_k^{\mathrm{cmd}}]^{\top}\), where
\begin{equation}
\omega_k^{\mathrm{cmd}}
=
\operatorname{sat}_{[-\omega_{\max},\omega_{\max}]}
\left(
\frac{
u_k^{\mathrm{filt}}
-
a_k^{\mathrm{des}}\sin(\varepsilon_{H,k})
}{
v_k^{\mathrm{des}}\cos(\varepsilon_{H,k})
}
\right).
\label{eq:implementation_final_yaw_rate}
\end{equation}

The main parameters are summarized in Table~\ref{tab:controller_parameters}. No horizon-scale solver such as IPOPT is used online: GP-FBLMPC remains closed form and the external filter is a bounded scalar correction. The horizon \(p=8\) provides a \(0.8~\mathrm{s}\) look-ahead at \(T=0.1~\mathrm{s}\), balancing prediction depth against the \(100~\mathrm{ms}\) control period. Its dominant horizon-dependent cost is repeated GP variance-gradient evaluation and covariance-sensitivity propagation. The tested value \(\lambda=1\) activates covariance correction but is not claimed to be generally optimal. The weights \((\alpha_\kappa,\alpha_\sigma)=(0.6,0.4)\) emphasize observed curvature slightly more than learned uncertainty; their scheduler-output sensitivity is reported in \hyperref[subsec:weight_sensitivity]{Section~\ref*{sec:field-exp}-\ref*{subsec:weight_sensitivity}}. The smoothing gain \(\beta=0.4\) corresponds to the time constant in \eqref{eq:beta_time_constant}. The CLF rate \(\rho=0.1\) provides a mild decrease condition, while \(p_{\mathrm{clf}}=10\) discourages slack but retains flexibility when the soft CLF competes with hard CBF or actuator limits \cite{wu2022safe}. Because input deviation and CLF slack have different scales, \(p_{\mathrm{clf}}\) is meaningful only with the implementation scaling. The CBF rate \(\gamma=0.05\) was selected to avoid aggressive boundary corrections. These are tested implementation choices rather than universal tuning rules.

\begin{table}[t]
\caption{Controller, scheduler, filter, and implementation parameters used in the reported field experiments unless otherwise stated.}
\label{tab:controller_parameters}
\centering
\footnotesize
\renewcommand{\arraystretch}{1.08}
\begin{tabularx}{\columnwidth}{@{}X X@{}}
\hline
Parameter & Value \\
\hline
Control rate & \(10~\mathrm{Hz}\) \\
Sampling period, \(T\) & \(0.1~\mathrm{s}\) \\
Localization rate & \(30~\mathrm{Hz}\) \\
Closest-waypoint search window & \(n_a=20,\ n_b=10\) \\
Reference waypoint spacing & \(0.05~\mathrm{m}\) \\
MPC horizon, \(p\) & \(8\) \\
Stage state weight, \(\mathbf{Q}\) & \(\mathbf{I}_{2\times 2}\) \\
Input weight, \(\mathbf{R}\) & \(2\mathbf{I}_{p\times p}\) \\
Terminal weight, \(\mathbf{P}\) & DARE solution \\
Uncertainty objective weight, \(\lambda\) & \(1\) \\
Curvature ratio weight, \(\alpha_{\kappa}\) & \(0.6\) \\
Uncertainty ratio weight, \(\alpha_{\sigma}\) & \(0.4\) \\
Speed smoothing gain, \(\beta\) & \(0.4\) \\
Uncertainty-ratio update rate & \(1~\mathrm{Hz}\) \\
Nominal speed interval & \(0.5\text{--}1.0~\mathrm{m/s}\) \\
Increased-speed interval & \(0.5\text{--}1.5~\mathrm{m/s}\) \\
CLF rate, \(\rho\) & \(0.1\) \\
CLF relaxation penalty, \(p_{\mathrm{clf}}\) & \(10\) \\
Lateral corridor, \(e_{\max}\) & \(0.2~\mathrm{m}\) \\
CBF rate, \(\gamma\) & \(0.05\) \\
Yaw-rate limit, \(\omega_{\max}\) & \(2~\mathrm{rad/s}\) \\
\hline
\end{tabularx}
\end{table}

Algorithm~\ref{alg:gp-fblmpc-full} summarizes online disturbance logging, fixed-model GP prediction, covariance propagation, speed scheduling, and applied-command filtering.

\begin{algorithm}[!t]
\caption{Onboard Implementation of the Proposed GP-FBLMPC Controller.}
\label{alg:gp-fblmpc-full}
\raggedright

\noindent
\begin{minipage}{\columnwidth}
\raggedright
\textbf{Input:} current pose \(\mathbf{q}_k\), reference path, previous closest index \(n_{k-1}\), previous FBL state \(\mathbf{z}_{k-1}\), previous virtual-input sequence \(\mathbf{u}_{k-1}\), previous applied virtual input \(u_{k-1}^{\mathrm{filt}}\), previous physical commands \(\mathbf{c}_{k-1},\mathbf{c}_{k-2}\), measured velocity history, trained GP models, and covariance history.\\[0.2em]
\textbf{Output:} physical command \(\mathbf{c}_k=[v_k^{\mathrm{des}},\omega_k^{\mathrm{cmd}}]^\top\).
\end{minipage}

\vspace{0.3em}
\begin{algorithmic}[1]
\STATE Read the latest localization estimate \(\mathbf{q}_k\) and measured velocity.
\STATE Find the closest reference waypoint index \(n_k\) using \eqref{eq:implementation_search_window}.
\STATE Compute \(\varepsilon_{L,k}\) and \(\varepsilon_{H,k}\) using \eqref{eq:lateral_error}--\eqref{eq:heading_error}; wrap \(\varepsilon_{H,k}\).
\STATE Compute \(v_k^{\mathrm{des}}\) and \(a_k^{\mathrm{des}}\) using \eqref{eq:kappa_ratio}--\eqref{eq:ades_speed}.
\STATE Form \(\mathbf{z}_k\) using \eqref{eq:clfcbf_state}.
\IF{\(k>0\)}
    \STATE Compute \(\mathbf{d}_{k-1}\) using \eqref{eq:implementation_residual_update}.
    \STATE Construct \(\mathbf{a}_{k-1}\) using \eqref{eq:implementation_gp_input_update} and append \((\mathbf{a}_{k-1},\mathbf{d}_{k-1})\) to the disturbance log.
\ENDIF
\STATE Initialize \(\mathbf q_{k|k}\leftarrow\mathbf q_k\), \(\mathbf z_{k|k}\leftarrow\mathbf z_k\), \(n_{k|k}\leftarrow n_k\), \(\boldsymbol\Sigma_{z,k|k}\leftarrow\mathbf 0\), and \(\mathbf g_k^{\mathrm{app}}\leftarrow\mathbf 0\).
\STATE Set the frozen rollout sequence \(\bar{\mathbf{u}}_{k|k}\leftarrow\mathbf{u}_{k-1}\).
\FOR{\(i=0\) \textbf{to} \(p-1\)}
    \STATE Compute \(v_{k+i|k}^{\mathrm{des}}\) and \(a_{k+i|k}^{\mathrm{des}}\) from local curvature and the available covariance ratio.
    \STATE Convert \(\bar{u}_{k+i|k}\) to \(\bar{\omega}_{k+i|k}\) using \eqref{eq:fbl_inverse_variable_speed}.
    \STATE Propagate \(\mathbf{q}_{k+i+1|k}\) using \eqref{eq:nominal_unicycle}.
    \STATE Update the closest predicted waypoint and compute \(\varepsilon_{L,k+i+1|k}\), \(\varepsilon_{H,k+i+1|k}\), and \(\mathbf{z}_{k+i+1|k}\).
    \STATE Form the predicted GP input \(\bar{\mathbf{a}}_{k+i|k}\) using the structure of \eqref{eq:disturbance_input}.
    \STATE Query the GP models to obtain \(\boldsymbol\mu^{d}_{i|k}\), \(\boldsymbol\Sigma^{d}_{i|k}\), and predictive-variance derivatives.
    \STATE Propagate \(\boldsymbol\Sigma_{z,k+i+1|k}\) using \eqref{eq:covariance_recursion}.
    \STATE Accumulate the trace-gradient contribution into \(\mathbf g_k^{\mathrm{app}}\).
\ENDFOR
\STATE Stack the GP mean residuals into \(\boldsymbol{\mu}^{d}_{y,k+1}\).
\STATE Compute \(\Delta\mathbf{u}_k^{\ast}\) using \eqref{eq:delta_u_uncertainty_final}.
\STATE Compute \(\mathbf{u}_k^{\ast}=\Delta\mathbf{u}_k^{\ast}+\mathbf{u}_{k-1}\) and extract \(u_k^{\ast}\).
\STATE Solve the reduced problem \eqref{eq:clf_cbf_reduced_1d} to obtain \(u_k^{\mathrm{filt}}\), with \(\delta_k\) recovered from \eqref{eq:clf_slack_elimination}.
\STATE Compute \(\omega_k^{\mathrm{cmd}}\) using \eqref{eq:implementation_final_yaw_rate}.
\STATE Send \(\mathbf{c}_k=[v_k^{\mathrm{des}},\omega_k^{\mathrm{cmd}}]^{\top}\) to the robot.
\STATE Store \(\mathbf{z}_k\), \(n_k\), \(u_k^{\mathrm{filt}}\), \(\mathbf{u}_k^{\ast}\), \(\mathbf{c}_k\), and the terminal covariance trace.
\STATE \textbf{return} \(\mathbf{c}_k\).
\end{algorithmic}
\end{algorithm}

\subsection{GP TRAINING, DATA PROVENANCE, AND UNCERTAINTY INTERPRETATION}
\label{sec:gp_training_protocol}

The implementation uses two separately trained scalar GP models with the eight-dimensional input in \eqref{eq:disturbance_input} and the two residual targets in \eqref{eq:disturbance_target}. Both models use squared-exponential kernels, consistent with GP-based learning and predictive-control formulations for robotic path following and motion control \cite{ostafew2016learning,wang2023learning,hewing2019cautious}. GP inputs and residual targets are standardized using the mean and standard deviation of the corresponding training data, and the kernel hyperparameters are learned by maximum marginal likelihood using 40 optimization restarts. Across the reported experiments, the GP training sets contain \(361\pm76\) transitions, with individual sizes from 240 to 466 samples. One transition is recorded at each controller update, so the sample-count variation primarily reflects traversal duration.

Training is performed offline, and the resulting model parameters are frozen during each evaluation run. Thus, online disturbance logging does not constitute online adaptation. The controller responds to changing conditions through posterior evaluation of a fixed GP, uncertainty propagation, speed scheduling, and feedback correction. Exact GP training has cubic computational cost and quadratic storage complexity in the number of retained samples, while posterior prediction also becomes increasingly expensive as the training set grows \cite{deisenroth2013gaussian}. This computational growth is particularly relevant for real-time GP-based MPC; in the GP-FBLMPC framework of \cite{wang2023learning}, GP prediction time increased as additional disturbance observations were accumulated across trials. Therefore, the fixed dense GP models used in this work are suitable for the retained dataset sizes considered here but do not establish scalability to substantially larger datasets. For larger-scale or continuously growing datasets, sparse or incremental GP formulations provide a natural means of limiting the computational burden \cite{wang2024learning,dang2025incremental}.

\subsection{REFERENCE PATH GENERATION}
\label{sec:reference_path_generation}

Predefined and teach-and-repeat paths use the same ordered global-pose representation,
\begin{equation}
\mathcal{P}
=
\left\{
(x_{p,n},y_{p,n},\theta_{p,n})
\right\}_{n=1}^{N_p},
\label{eq:implementation_path_representation}
\end{equation}
where \(n\) is the waypoint index and \(N_p\) is the number of stored poses. The same closest-waypoint, path-error, curvature, and speed-scheduling procedures therefore apply to both path types.

The predefined paths were generated offline by simulating \eqref{eq:nominal_unicycle} at constant forward speed over straight segments with zero yaw rate and turns specified by radius, angle, and direction. The pose was integrated at \(0.001~\mathrm{s}\), and a waypoint was retained whenever its distance from the previous waypoint exceeded \(0.05~\mathrm{m}\). This produced the spatially sampled infinity and long paths shown in \hyperref[fig:exp1_paths]{Figure~\ref*{fig:exp1_paths}}.

For the teach-and-repeat experiments, the reference path was recorded during a teaching traversal following the geometric teach-and-repeat paradigm~\cite{furgale2010visual,marshall2008autonomous}. The localization pose was retained whenever the planar displacement from the preceding waypoint exceeded $0.05~\mathrm{m}$, and the measured heading was stored with each accepted position. During the repeat traversal, the timestamps were discarded and the stored pose sequence was treated as a geometric reference path. The same closest-waypoint association, FBL-state construction, curvature estimation, GP-FBLMPC, speed scheduling, and CLF-CBF filtering procedures used for the predefined paths were then applied. Thus, these experiments evaluate geometric path-following repeatability on taught routes rather than route-localization or map-reuse performance. Representative taught reference paths are shown in \hyperref[fig:exp3_three_paths]{Figure~\ref*{fig:exp3_three_paths}}.

\section{FIELD EXPERIMENTS}
\label{sec:field-exp}

All experiments were conducted using an AgileX Scout Mini differential-drive mobile robot on outdoor snow-and-ice terrain, as shown in \hyperref[fig:snow_ice_terrain]{Figure~\ref*{fig:snow_ice_terrain}}. The controller was executed onboard an NVIDIA Jetson AGX Orin in a nominal \(10~\mathrm{Hz}\) loop, corresponding to \(T=0.1~\mathrm{s}\). Robot pose was estimated using a Fixposition Vision-RTK2 localization unit operating at \(30~\mathrm{Hz}\), which fuses visual-inertial odometry, dual RTK-GNSS, and wheel odometry into a global pose estimate. The measured update-time overruns and the resulting soft real-time scope are reported in \hyperref[subsec:experiment_discussion]{Section~\ref*{sec:field-exp}-\ref*{subsec:experiment_discussion}}.

The controller configurations and staged comparisons are summarized in Tables~\ref{tab:controller_configurations} and~\ref{tab:experiment_matrix}, respectively. Unless otherwise stated, the GP models were trained offline using data collected from an initial traversal of the predefined infinity path shown in \hyperref[fig:exp1_paths]{Figure~\ref*{fig:exp1_paths}}. During each evaluation run, the trained GP models were fixed; no online GP retraining was performed inside the control loop. Evaluation included subsequent traversals of the infinity path and geometries not used for GP training. The latter include the predefined long path, the increased-speed teach-and-repeat paths, and the long-distance teach-and-repeat path.

Experiments~1 and~2 report descriptive statistics from five scored traversals per controller on each of the two predefined paths. Experiment~3 reports one base-framework traversal and one full-framework traversal for each of the three increased-speed taught paths and for the \(176.08~\mathrm{m}\) taught route. The Experiment~3 results are interpreted by route and test condition.

\subsection{EXPERIMENTAL PROTOCOL AND EVALUATION METRICS}
\label{subsec:experiment_protocol}

Table~\ref{tab:controller_configurations} identifies the active modules in each controller configuration, and Table~\ref{tab:experiment_matrix} summarizes the comparisons and evaluated traversals. Experiments~1 and~2 vary one component at a time. The comparisons use controller-group summaries within each path. A completed traversal is the unit of analysis. The control samples within a traversal are used to calculate its tracking and corridor metrics.

\begin{table*}[t]
\caption{Controller configurations used in the staged field comparisons. ``Yes'' denotes that the corresponding GP, uncertainty-objective, speed-adjustment, or CLF-CBF filtering module is active.}
\label{tab:controller_configurations}
\centering
\footnotesize
\renewcommand{\arraystretch}{1.08}
\begin{tabular}{@{}l c c c c@{}}
\hline
Controller configuration & GP mean & Uncertainty objective & Speed adjuster & CLF-CBF filter \\
\hline
Mean-only GP-FBLMPC & Yes & No & No & No \\
Uncertainty-aware GP-FBLMPC & Yes & Yes & No & No \\
Constant-speed GP-FBLMPC & Yes & Yes & No & No \\
Speed-adjusted GP-FBLMPC & Yes & Yes & Yes & No \\
Base framework & Yes & No & No & No \\
Full framework & Yes & Yes & Yes & Yes \\
\hline
\end{tabular}
\end{table*}

\begin{table}[t]
\caption{Staged field-experiment design and number of evaluated traversals.}
\label{tab:experiment_matrix}
\centering
\footnotesize
\renewcommand{\arraystretch}{1.08}
\begin{tabularx}{\columnwidth}{@{}l X X@{}}
\hline
Experiment & Controller comparison & Evaluated traversals \\
\hline
Experiment~1 & Mean-only vs. uncertainty-aware objective at fixed speed & Five per controller on each of two predefined paths \\
Experiment~2 & Constant speed vs. scheduled speed at comparable mean commands & Five per controller on each of two predefined paths \\
Experiment~3 & Base vs. full framework in teach-and-repeat & One per controller on each of three increased-speed paths and the extended route \\
\hline
\end{tabularx}
\end{table}

Tracking performance was assessed using the lateral error \(\varepsilon_L\) and heading error \(\varepsilon_H\). For each trial, the root-mean-square error (RMSE) was computed as
\begin{equation}
\mathrm{RMSE}_{\varepsilon^\ast}
=
\sqrt{
\frac{1}{n}
\sum_{i=1}^{n}
\left(\varepsilon_i^\ast-\varepsilon_{d,i}^\ast\right)^2
},
\label{eq:rmse_metric}
\end{equation}
where \(\varepsilon^\ast\in\{\varepsilon_L,\varepsilon_H\}\), \(n\) is the number of samples collected during a test, and \(\varepsilon_{d,i}^\ast\) is the desired error. Since path-following aims to regulate both lateral and heading errors to zero, \(\varepsilon_{L,d}=\varepsilon_{H,d}=0\). Therefore, the RMSE measures the average tracking deviation over the full trial. The maximum absolute error was computed as
\begin{equation}
\varepsilon^\ast_{\max}
=
\max_{1\le i\le n}
\left|
\varepsilon_i^\ast
\right|,
\label{eq:max_error_metric}
\end{equation}
which captures the largest observed lateral or heading deviation.

For experiments involving the lateral-error corridor, the strict corridor exceedance at sample \(k\) was computed as
\begin{equation}
e_{\mathrm{exc},k}
=
\max\left(0,\; |\varepsilon_{L,k}|-e_{\max}\right),
\label{eq:lateral_exceedance_sample}
\end{equation}
where \(e_{\max}=0.20~\mathrm{m}\). The maximum strict exceedance is then
\begin{equation}
e_{\mathrm{exc}}^{\max}
=
\max_k e_{\mathrm{exc},k}.
\label{eq:max_lateral_exceedance}
\end{equation}
To conservatively quantify both strict exceedance and boundary contact, the percentage of samples at or beyond the corridor boundary was computed as
\begin{equation}
r_{\mathrm{bd}}
=
\frac{
\#\{k:|\varepsilon_{L,k}|\ge e_{\max}\}
}{
N
}
\times 100\%,
\label{eq:boundary_contact_rate}
\end{equation}
where \(N\) is the total number of samples. The corresponding accumulated boundary-contact time was computed as
\begin{equation}
T_{\mathrm{bd}}
=
\sum_{k:\,|\varepsilon_{L,k}|\ge e_{\max}} \Delta t_k,
\label{eq:boundary_contact_time}
\end{equation}
where \(\Delta t_k\) is the sampling interval associated with sample \(k\). Because \eqref{eq:boundary_contact_rate} counts samples that touch the boundary, it is possible to have nonzero boundary-contact percentage while the maximum strict exceedance in \eqref{eq:max_lateral_exceedance} remains \(0.00~\mathrm{m}\).

For consistent interpretation of the experimental figures, the panels labeled ``GP lateral error'' and ``GP heading error'' in Figures~\ref{fig:exp2_comparison_infinity}, \ref{fig:exp2_comparison_long}, and~\ref{fig:exp3_long_distance} show derived first-step physical tracking-error predictions from the GP-corrected FBL state, not the raw residual targets \(d_1,d_2\). Their shaded bands are transformed marginal \(\mu\pm2\sigma\) envelopes and are not asserted to provide calibrated coverage.

\subsection{EXPERIMENT 1: EFFECT OF UNCERTAINTY-AWARE MPC OBJECTIVE}
\label{subsec:exp1}

\begin{figure}[t]
\centering
\includegraphics[width=\columnwidth]{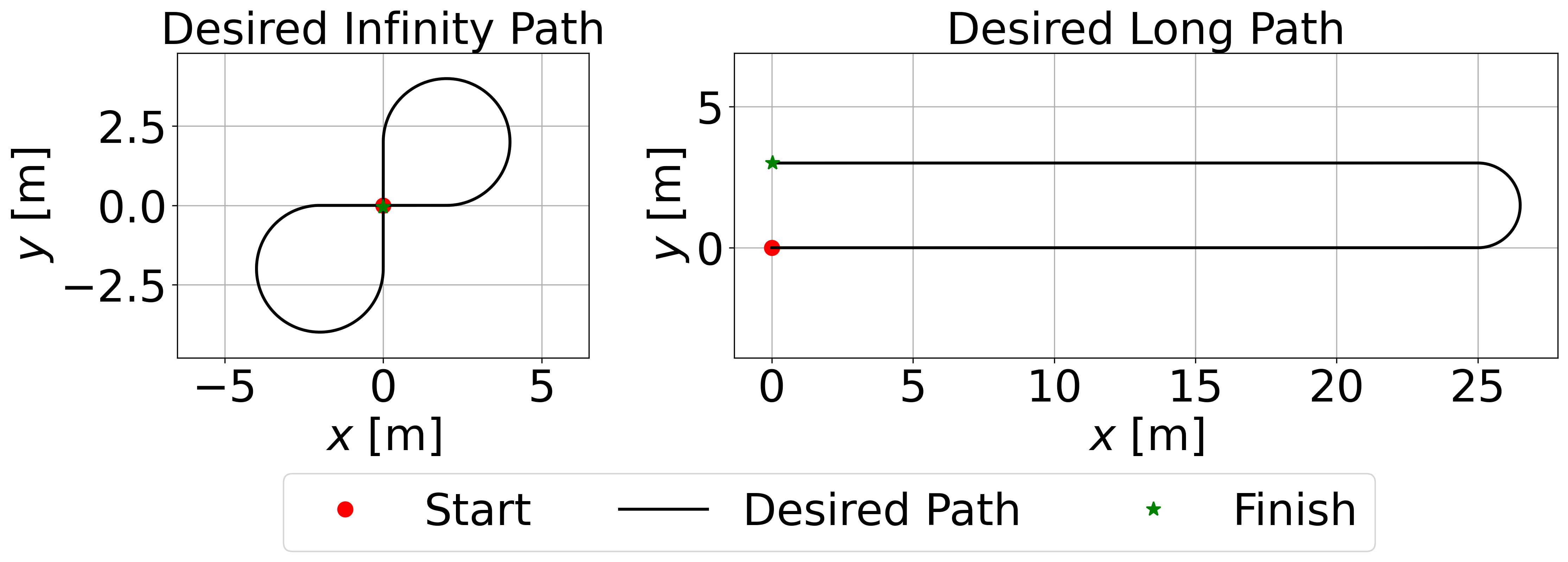}
\caption{Predefined reference paths shared by Experiments~1 and~2. The \(26.85~\mathrm{m}\) infinity path contains repeated turning and connecting segments; the \(54.71~\mathrm{m}\) long path contains extended straight sections and one turnaround. Red and green markers denote the start and finish, respectively.}
\label{fig:exp1_paths}
\end{figure}

Experiment~1 isolates the uncertainty objective by comparing \(\lambda=0\) (mean-only \(J_k^{\mathrm{base}}\)) with \(\lambda=1\) (uncertainty-aware \(J_k^{\mathrm{tot}}\)); all other settings and GP models were fixed. Each controller completed five runs at \(1.0~\mathrm{m/s}\) on the \(26.85~\mathrm{m}\) infinity and \(54.71~\mathrm{m}\) long paths in Figure~\ref{fig:exp1_paths}.

\begin{figure}[t]
\includegraphics[width=0.98\columnwidth]{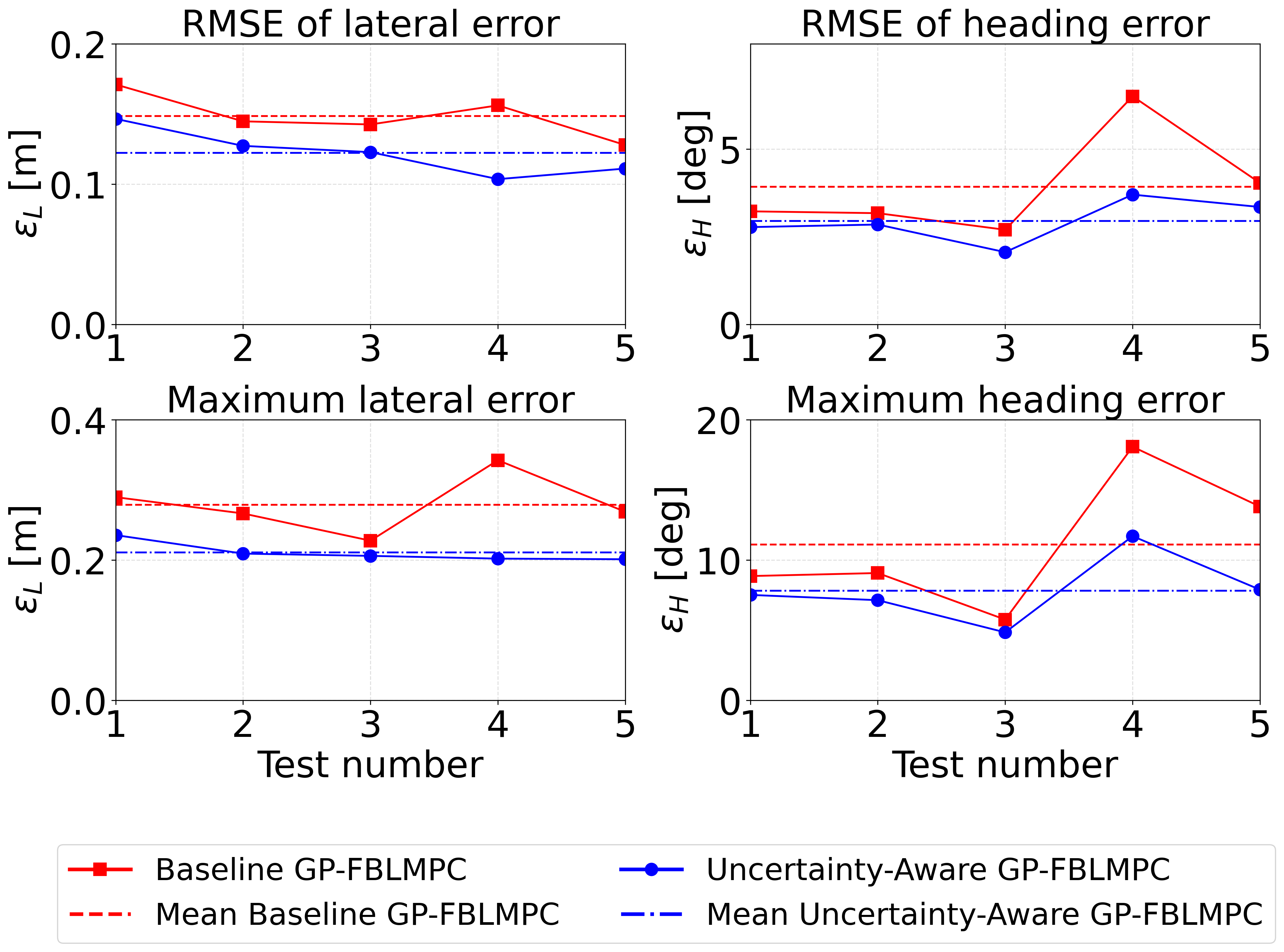}
\caption{Experiment~1 trial-wise tracking comparison on the infinity path over five runs. Red squares denote mean-only GP-FBLMPC using \(J_k^{\mathrm{base}}\), and blue circles denote uncertainty-aware GP-FBLMPC using \(J_k^{\mathrm{tot}}\). The top row reports RMSE of \(\varepsilon_L\) [m] and \(\varepsilon_H\) [deg]; the bottom row reports the corresponding maximum absolute errors. Horizontal dashed and dash-dotted lines denote the five-run means.}
\label{fig:exp1_infinity_results}
\end{figure}

\begin{figure}[t]
\includegraphics[width=0.98\columnwidth]{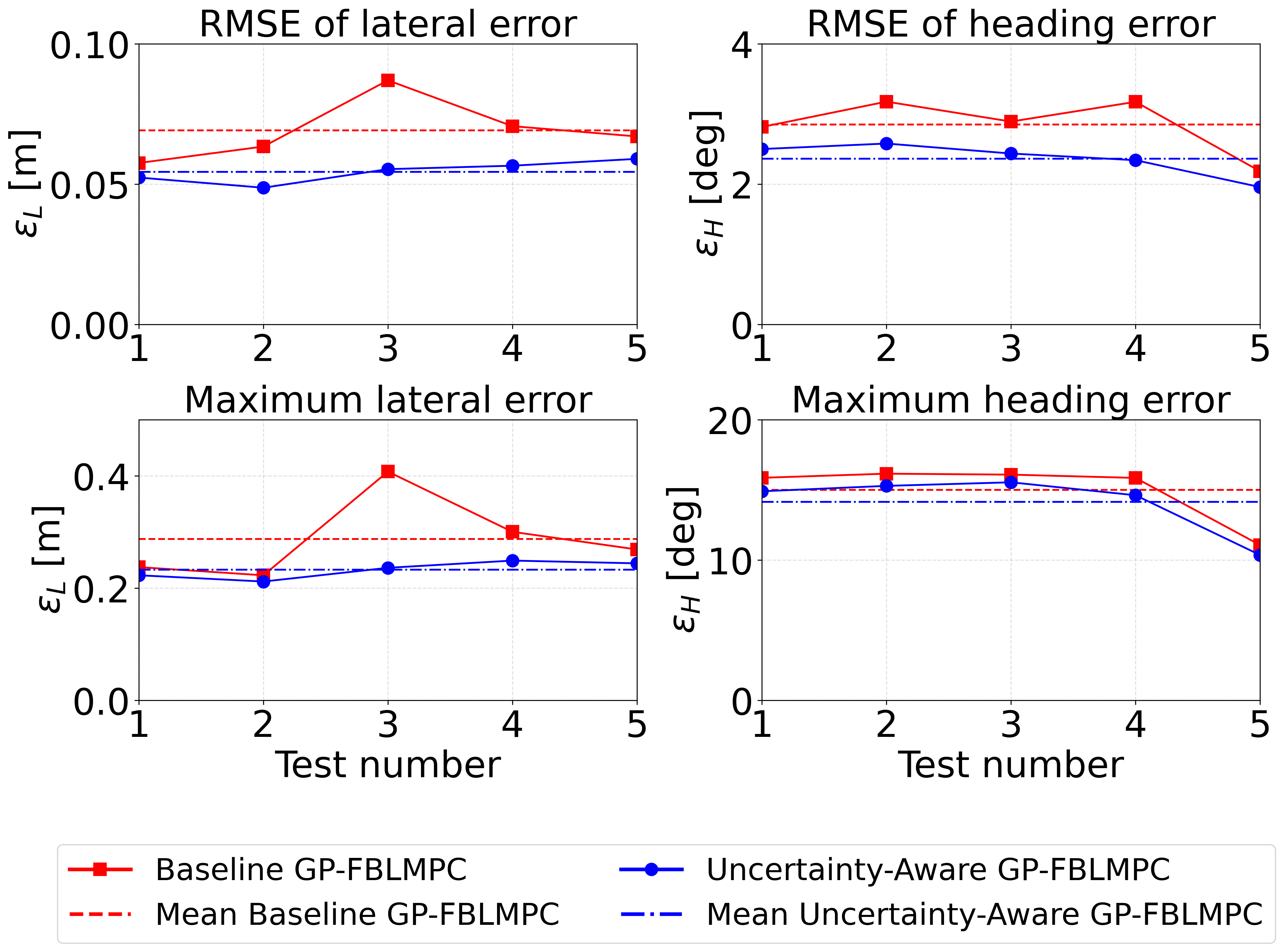}
\caption{Experiment~1 trial-wise tracking comparison on the long path over five runs. The controllers, panel order, units, markers, and horizontal mean-line convention are the same as in Figure~\ref{fig:exp1_infinity_results}.}
\label{fig:exp1_long_results}
\end{figure}

Figures~\ref{fig:exp1_infinity_results} and~\ref{fig:exp1_long_results} show the trial-wise metrics; Table~\ref{tab:exp1_results} reports their mean and standard deviation. All four mean error metrics in Table~\ref{tab:exp1_results} were lower with the uncertainty-aware objective. For example, on the long path, the mean lateral RMSE decreased from \(0.07~\mathrm{m}\) to \(0.05~\mathrm{m}\). The tracking error reductions ranged from \(20.0\%\) to \(29.7\%\) on the infinity path and from \(5.7\%\) to \(28.6\%\) on the long path. The stronger and more uniform gain on the repeated-turn path is consistent with covariance-sensitive updates being relevant more often there; this is a mechanism-consistent interpretation rather than a separate causal test. The trial-wise plots show the associated run-to-run variation.

\begin{table}[t]
\caption{Experiment~1 tracking errors for mean-only \(J_k^{\mathrm{base}}\) and uncertainty-aware \(J_k^{\mathrm{tot}}\) GP-FBLMPC at \(1.0~\mathrm{m/s}\). Each entry is the mean~$\pm$~standard deviation over five runs; lower RMSE and maximum absolute error indicate better tracking.}
\label{tab:exp1_results}
\centering
\footnotesize
\renewcommand{\arraystretch}{1.08}
\resizebox{\columnwidth}{!}{%
\begin{tabular}{@{}l l c c c c@{}}
\hline
\multirow{2}{*}{Path} & \multirow{2}{*}{Controller}
& \multicolumn{2}{c}{RMSE} 
& \multicolumn{2}{c}{Max. Abs. Error} \\
\cline{3-6}
& & \(\varepsilon_L\) [m] & \(\varepsilon_H\) [$^\circ$] & \(\varepsilon_L\) [m] & \(\varepsilon_H\) [$^\circ$] \\
\hline
Infinity & Mean-only, \(J_k^{\mathrm{base}}\) 
& \(0.15 \pm 0.02\) & \(3.93 \pm 1.52\) & \(0.28 \pm 0.04\) & \(11.12 \pm 4.84\) \\
Infinity & Uncertainty-aware, \(J_k^{\mathrm{tot}}\) 
& \(0.12 \pm 0.02\) & \(2.95 \pm 0.62\) & \(0.21 \pm 0.01\) & \(7.82 \pm 2.47\) \\
\hline
Long & Mean-only, \(J_k^{\mathrm{base}}\) 
& \(0.07 \pm 0.01\) & \(2.85 \pm 0.41\) & \(0.29 \pm 0.07\) & \(15.01 \pm 2.20\) \\
Long & Uncertainty-aware, \(J_k^{\mathrm{tot}}\) 
& \(0.05 \pm 0.00\) & \(2.36 \pm 0.24\) & \(0.23 \pm 0.02\) & \(14.15 \pm 2.14\) \\
\hline
\end{tabular}%
}
\end{table}

\subsection{EXPERIMENT 2: EFFECT OF CURVATURE- AND UNCERTAINTY-BASED SPEED ADJUSTMENT}
\label{subsec:exp2-speed-adjustment}

Experiment~2 isolates speed scheduling: both controllers use the same uncertainty-aware GP-FBLMPC objective and trained GPs, and differ only in whether forward speed is fixed or scheduled from curvature and propagated GP uncertainty.

The same predefined infinity and long paths in \hyperref[fig:exp1_paths]{Figure~\ref*{fig:exp1_paths}} were used. Before the five reported evaluation runs, a separate initialization traversal of the infinity path was completed without trained GP models. During that traversal, GP-FBLMPC used zero GP prior correction and the speed adjuster used only the curvature component in \eqref{eq:alpha_speed}. The resulting data were used to train the GP models offline. The trained models were then fixed for all reported Experiment~2 evaluations, in which the full scheduler used both path curvature and propagated GP uncertainty. The initialization traversal was not included in the five-run tracking statistics.

\begin{figure}[t]
\centering
\includegraphics[width=\columnwidth]{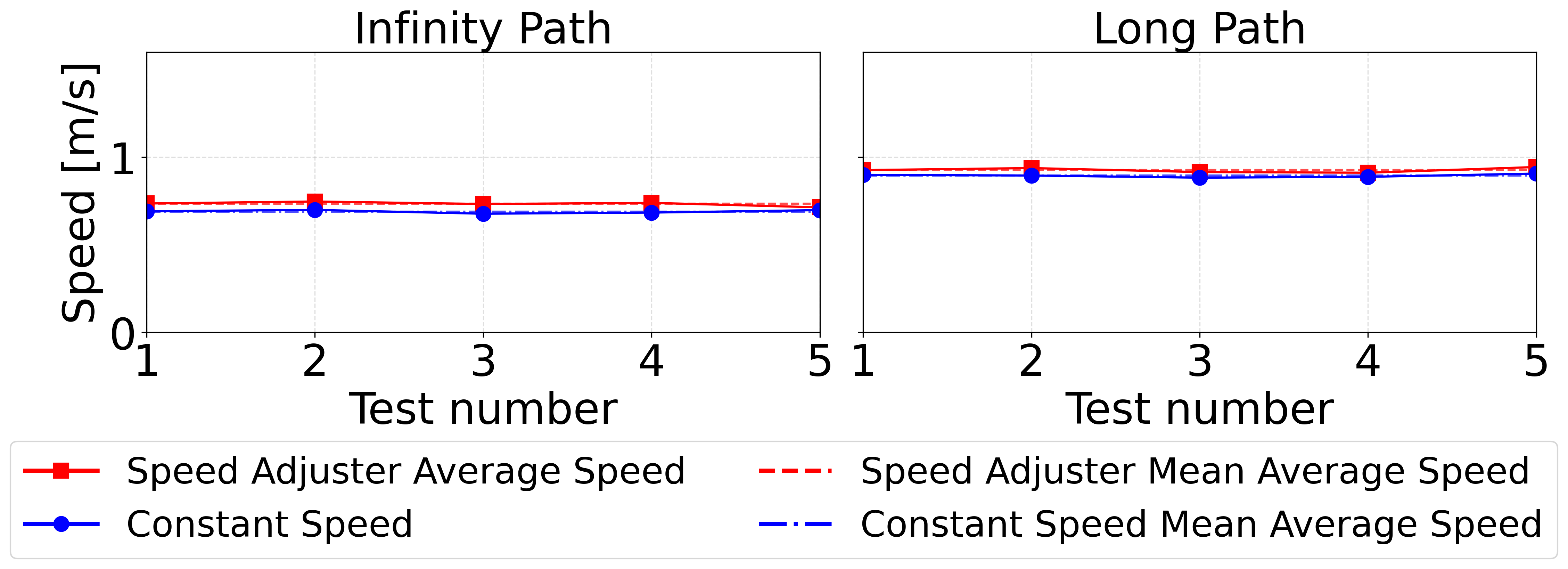}
\caption{Experiment~2 commanded-speed matching on the infinity path (left) and long path (right). Markers show the run-wise mean commanded speeds for five speed-adjusted trials and the corresponding constant-speed baselines; horizontal dashed and dash-dotted lines show their five-run mean levels. These data define the comparisons at comparable mean commanded speeds in Table~\ref{tab:exp2_results}.}
\label{fig:exp2_average_speed}
\end{figure}

The fixed baseline speed for each path was selected from the mean forward-speed command of the speed-adjusted controller over five traversals, as shown in \hyperref[fig:exp2_average_speed]{Figure~\ref*{fig:exp2_average_speed}}. The scheduled and constant-speed commands averaged \(0.73\) and \(0.70~\mathrm{m/s}\), respectively, on the infinity path, and \(0.93\) and \(0.90~\mathrm{m/s}\) on the long path. These values describe commanded forward speed. In all variable-speed trials, the speed adjuster was constrained to the interval \(0.5~\mathrm{m/s}\) to \(1.0~\mathrm{m/s}\).

\begin{figure*}[t]
\centering
\includegraphics[width=0.98\textwidth]{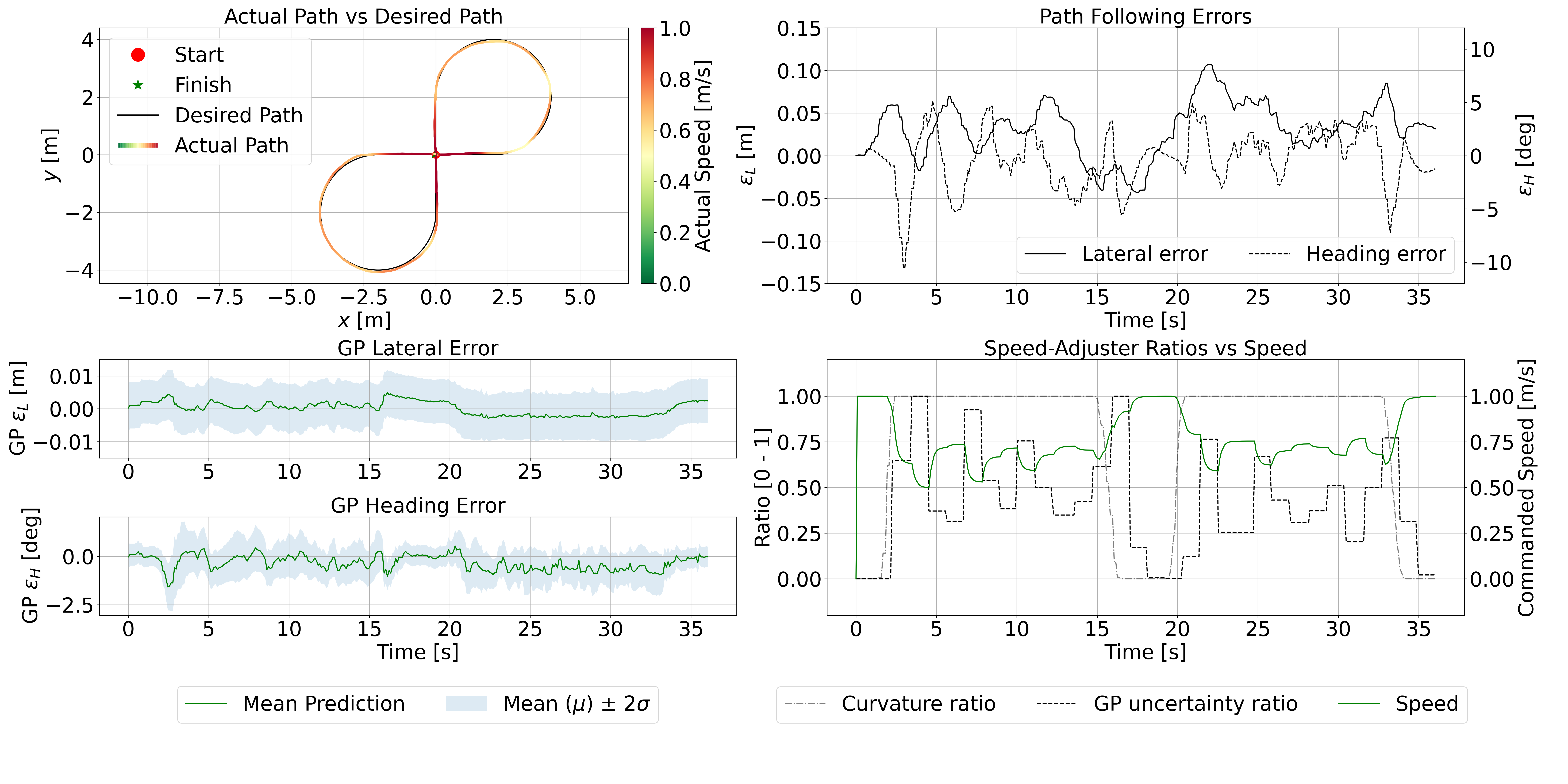}
\caption{Representative Experiment~2 speed-adjusted rollout on the infinity path. Top left: reference and measured paths, with the measured path colored by speed; top right: measured \(\varepsilon_L\) [m] and \(\varepsilon_H\) [deg]. Bottom left: first-step GP-corrected predictions mapped from the FBL state to the same physical tracking-error coordinates, with transformed marginal \(\mu\pm2\sigma\) envelopes. These curves are not the raw residual targets \(d_1,d_2\), and the envelopes are not asserted to provide calibrated coverage. Bottom right: \(r_{\kappa,k}\), \(r_{\sigma,k}\), and \(v_k^{\mathrm{des}}\).}
\label{fig:exp2_comparison_infinity}
\end{figure*}

\begin{figure*}[t]
\centering
\includegraphics[width=0.98\textwidth]{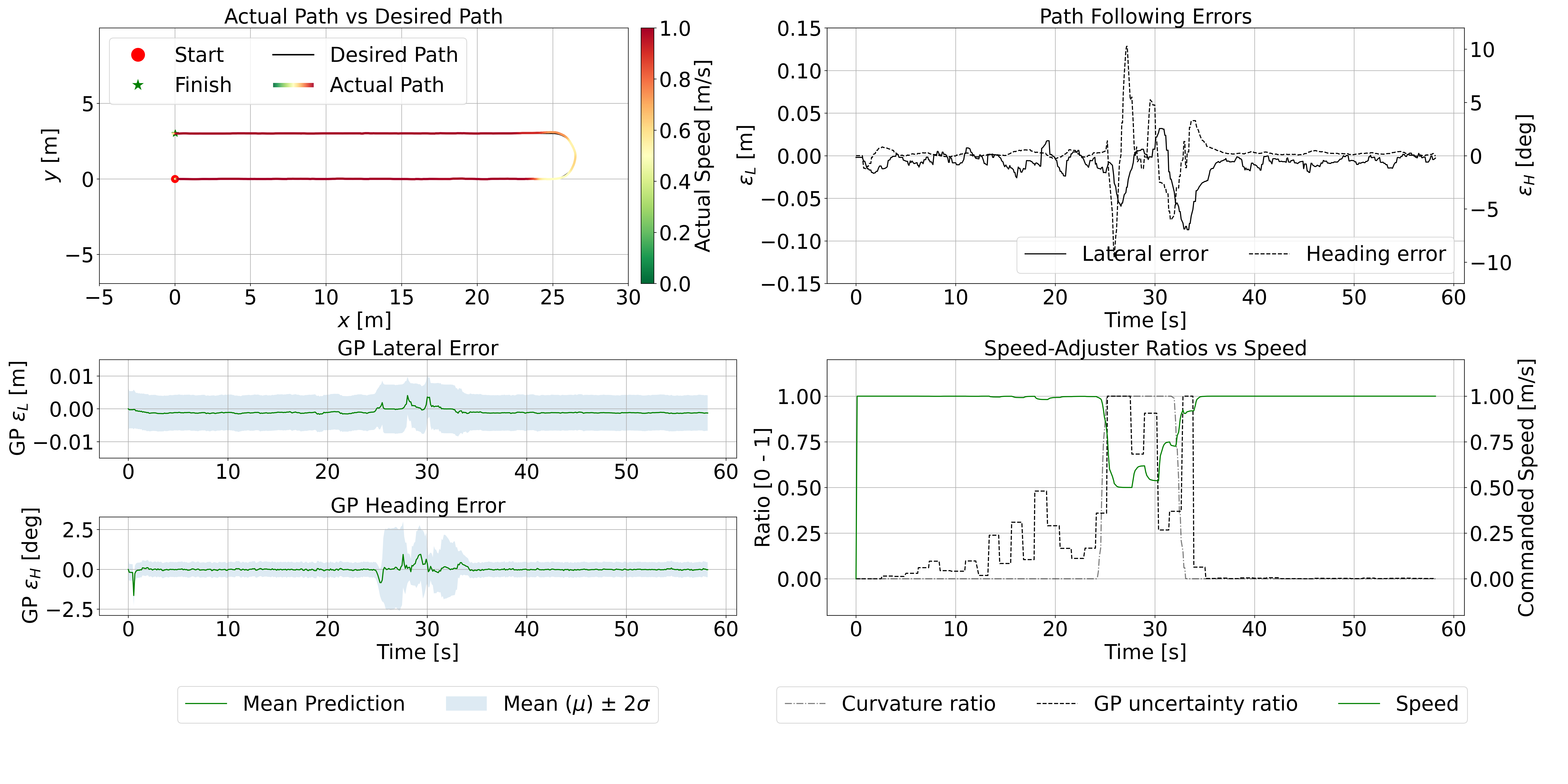}
\caption{Representative Experiment~2 speed-adjusted rollout on the long path. The panel order, symbols, units, and derived GP tracking-error and marginal-envelope conventions are the same as in Figure~\ref{fig:exp2_comparison_infinity}.}
\label{fig:exp2_comparison_long}
\end{figure*}

Figures~\ref{fig:exp2_comparison_infinity} and~\ref{fig:exp2_comparison_long} show that the scheduler responds differently to the two geometries. On the infinity path, speed decreases recur through the turning regions, with their magnitude moderated by the uncertainty ratio. On the long path, speed remains near the upper limit over most straight segments and decreases mainly around the localized turn. This contrast demonstrates path-dependent scheduling rather than uniform slowing; the separate influence of each scheduler input is examined in the offline replay of \hyperref[subsec:weight_sensitivity]{Section~\ref*{sec:field-exp}-\ref*{subsec:weight_sensitivity}}.

\begin{figure}[t]
\includegraphics[width=0.98\columnwidth]{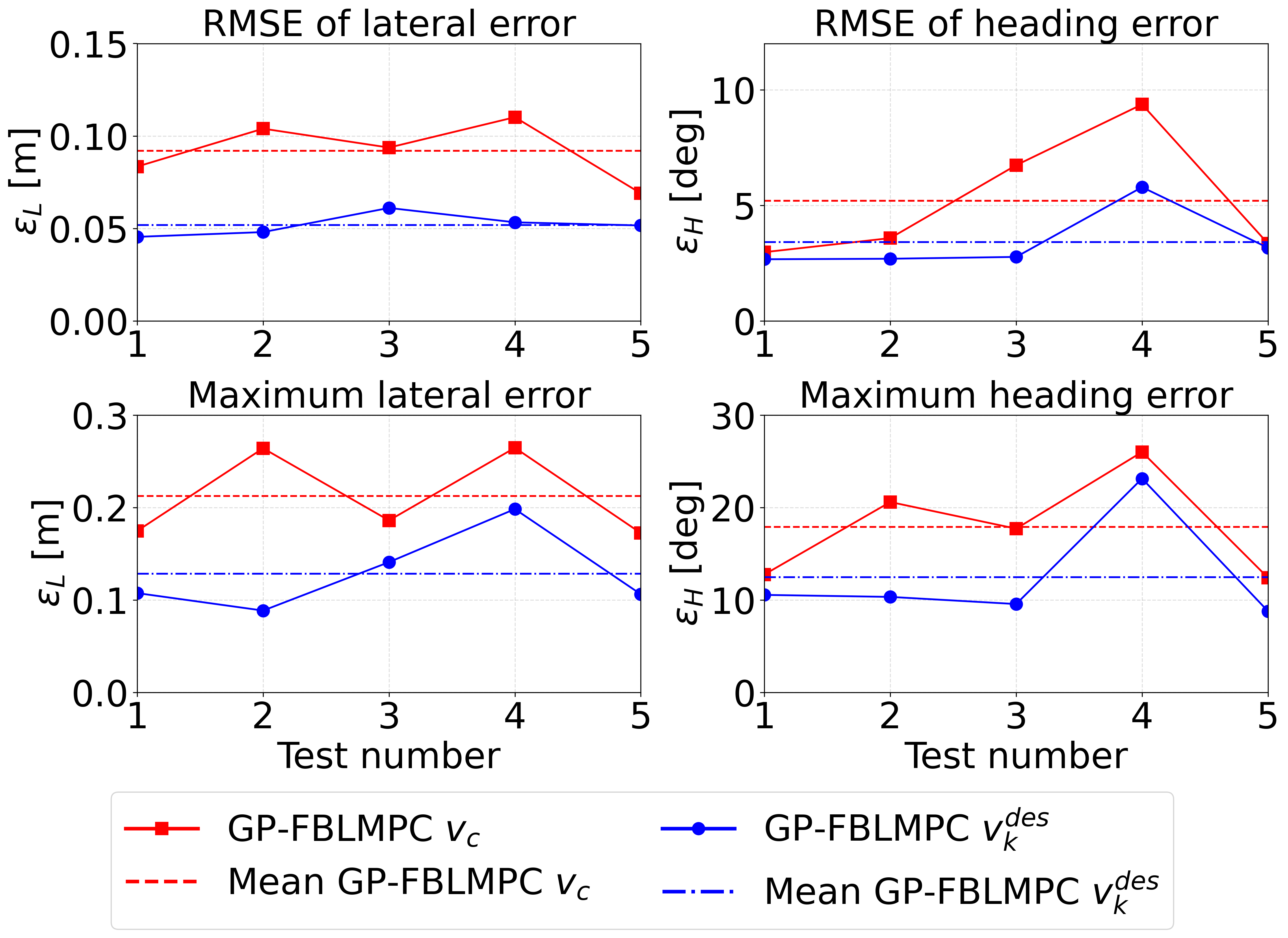}
\caption{Experiment~2 trial-wise tracking comparison on the infinity path at comparable mean commanded speeds over five runs. Red squares denote the \(0.7~\mathrm{m/s}\) constant-speed baseline, and blue circles denote speed-adjusted GP-FBLMPC. The panel order, units, and horizontal mean-line convention follow Figure~\ref{fig:exp1_infinity_results}.}
\label{fig:exp2_infinity_results}
\end{figure}

\begin{figure}[t]
\includegraphics[width=0.98\columnwidth]{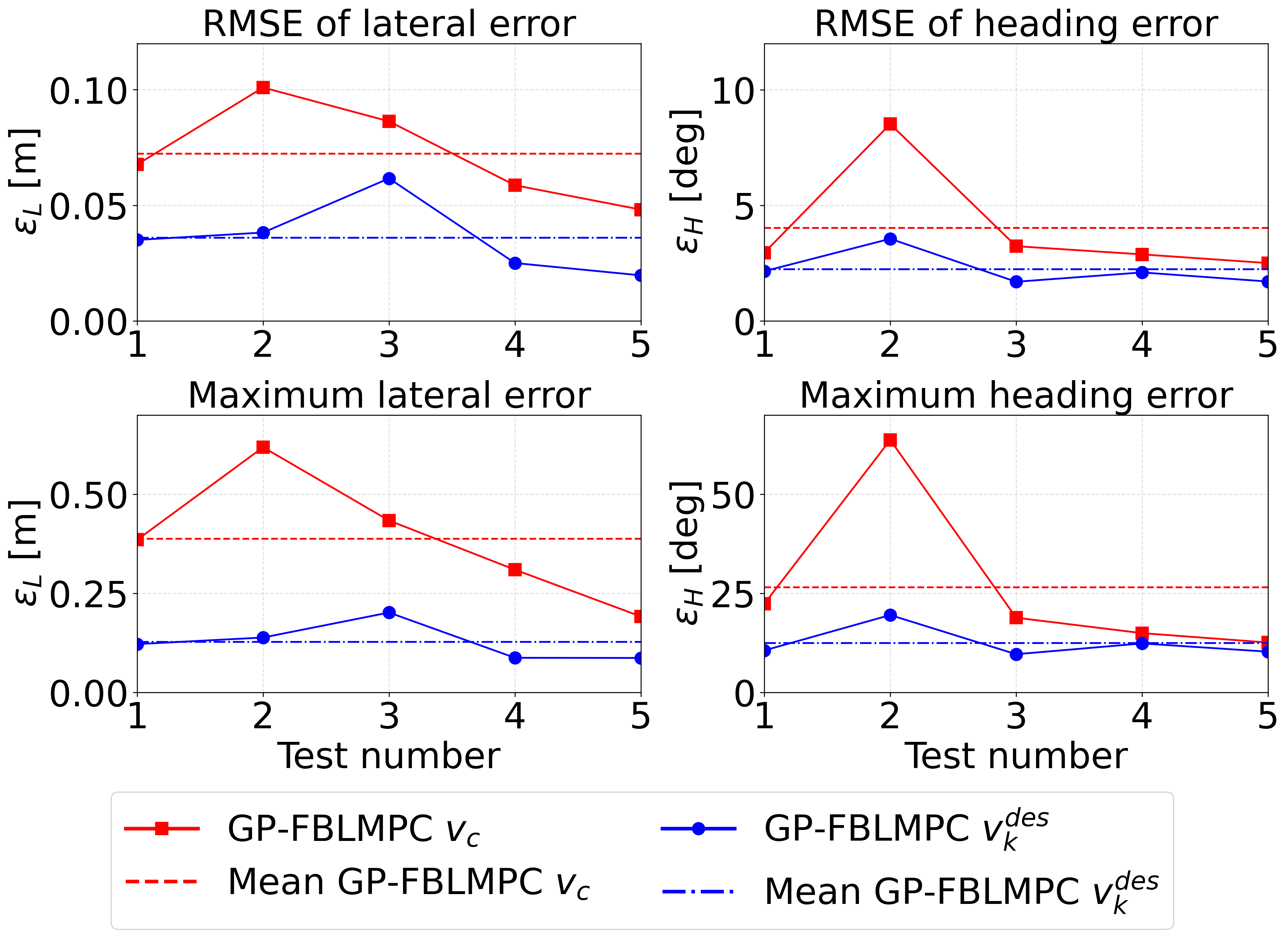}
\caption{Experiment~2 trial-wise tracking comparison on the long path at comparable mean commanded speeds over five runs. The constant-speed baseline is \(0.9~\mathrm{m/s}\); the panel order, units, markers, and horizontal mean-line convention are the same as in Figure~\ref{fig:exp2_infinity_results}.}
\label{fig:exp2_long_results}
\end{figure}

Figures~\ref{fig:exp2_infinity_results} and~\ref{fig:exp2_long_results} show the trial-wise errors; Table~\ref{tab:exp2_results} reports their mean and standard deviation. At comparable mean commanded speeds, all four aggregate error metrics were lower with scheduling. The reductions ranged from \(30.3\%\) to \(44.4\%\) on the infinity path and from \(42.9\%\) to \(66.7\%\) on the long path. On the long path, the mean per-traversal peak absolute lateral error decreased from \(0.39~\mathrm{m}\) to \(0.13~\mathrm{m}\) with scheduling, with mean forward-speed commands of \(0.90~\mathrm{m/s}\) for the baseline and \(0.93~\mathrm{m/s}\) for the scheduled controller. Together with the localized speed reductions in the preceding figures, the comparison supports the benefit of allocating speed along the path under the tested conditions.

\begin{table}[t]
\caption{Experiment~2 tracking errors for constant-speed and speed-adjusted uncertainty-aware GP-FBLMPC at comparable mean commanded speeds. Each entry is the mean~$\pm$~standard deviation over five runs; lower RMSE and maximum absolute error indicate better tracking.}
\label{tab:exp2_results}
\centering
\footnotesize
\renewcommand{\arraystretch}{1.08}
\resizebox{\columnwidth}{!}{%
\begin{tabular}{@{}l l c c c c@{}}
\hline
Path & Controller 
& \multicolumn{2}{c}{RMSE} 
& \multicolumn{2}{c}{Max. Abs. Error} \\
\cline{3-6}
& & \(\varepsilon_L\) [m] & \(\varepsilon_H\) [$^\circ$] & \(\varepsilon_L\) [m] & \(\varepsilon_H\) [$^\circ$] \\
\hline
Infinity & Constant speed 
& \(0.09 \pm 0.02\) & \(5.20 \pm 2.77\) & \(0.21 \pm 0.05\) & \(17.89 \pm 5.69\) \\
Infinity & Speed adjusted 
& \(0.05 \pm 0.01\) & \(3.41 \pm 1.34\) & \(0.13 \pm 0.04\) & \(12.47 \pm 6.00\) \\
\hline
Long & Constant speed 
& \(0.07 \pm 0.02\) & \(4.01 \pm 2.53\) & \(0.39 \pm 0.16\) & \(26.49 \pm 21.14\) \\
Long & Speed adjusted 
& \(0.04 \pm 0.02\) & \(2.24 \pm 0.77\) & \(0.13 \pm 0.05\) & \(12.47 \pm 4.07\) \\
\hline
\end{tabular}%
}
\end{table}

\subsection{EXPERIMENT 3: FULL FRAMEWORK IN TEACH-AND-REPEAT OPERATION}
\label{subsec:exp3}

Experiment~3 compares the base and full architectures on geometric references recorded during teaching traversals. The base framework uses mean-corrected GP-FBLMPC at matched constant speed; the full framework adds the uncertainty objective, speed scheduler, and external CLF-CBF filter. The prescribed lateral-error corridor is \(|\varepsilon_L|\le e_{\max}\), with \(e_{\max}=0.20~\mathrm{m}\). Because all three modules are added together, this experiment provides system-level evidence and does not isolate the filter's tracking contribution.

\subsubsection{Increased-speed teach-and-repeat evaluation}

Three taught paths were evaluated with an allowable speed range of \(0.5\text{--}1.5~\mathrm{m/s}\). For each path, the base-controller speed was matched to the full framework's mean speed.

\begin{figure*}[t]
\centering
\includegraphics[width=\textwidth]{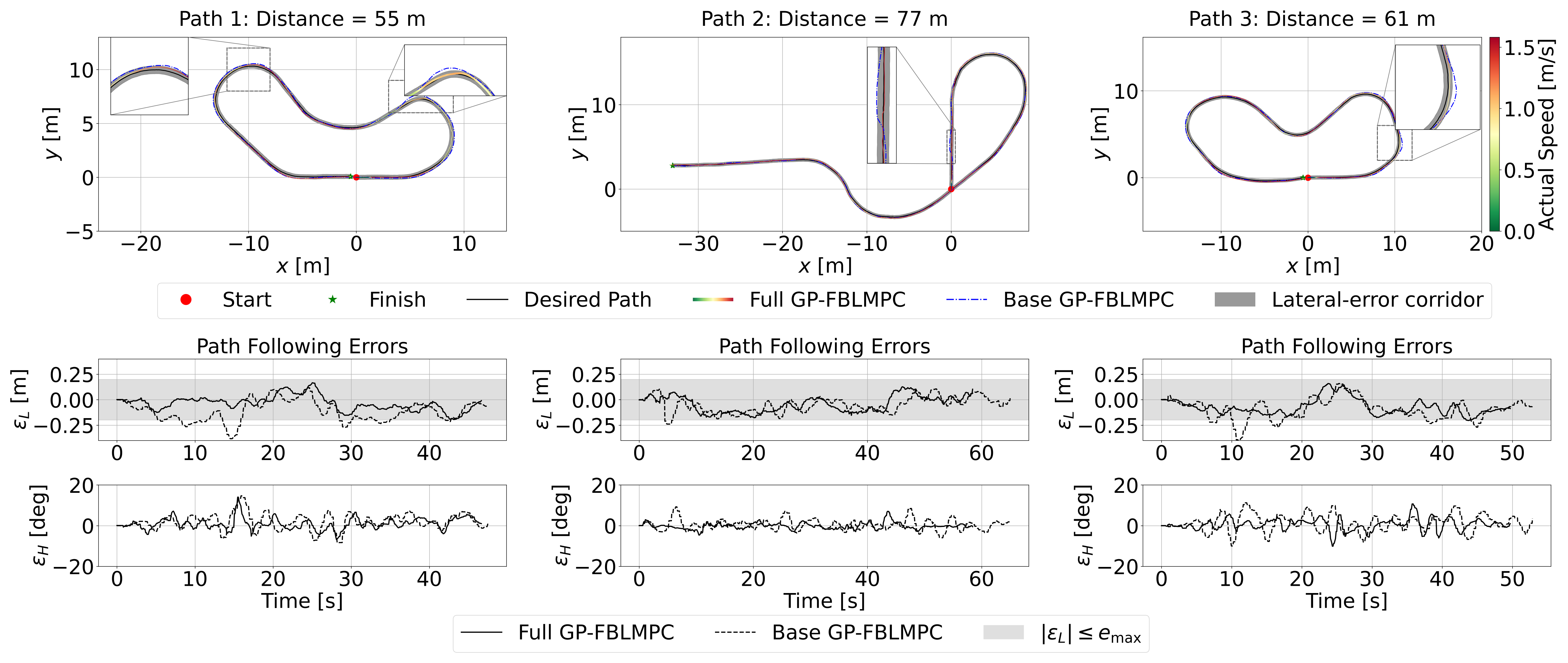}
\caption{Increased-speed teach-and-repeat comparison of the base and full frameworks on three taught paths of \(55\), \(77\), and \(61~\mathrm{m}\). The full framework activates the uncertainty objective, speed adjuster, and external CLF-CBF command filter; the base framework uses mean-only GP-FBLMPC at a matched constant speed. Top panels show reference trajectories and trajectories estimated from the fused pose, with the full-framework trajectory colored by speed. Insets enlarge estimated base-framework corridor exceedances. Bottom panels show lateral and heading errors derived from the fused pose, \(\varepsilon_L\) [m] and \(\varepsilon_H\) [deg]. Gray bands indicate \(|\varepsilon_L|\le e_{\max}=0.20~\mathrm{m}\).}
\label{fig:exp3_three_paths}
\end{figure*}

\hyperref[fig:exp3_three_paths]{Figure~\ref*{fig:exp3_three_paths}} shows the three increased-speed teach-and-repeat comparisons. Across the three paths, the fused-pose estimates showed smaller lateral excursions with the full framework. On Path~1, it reduced lateral RMSE from \(0.16~\mathrm{m}\) to \(0.08~\mathrm{m}\) and maximum lateral error from \(0.38~\mathrm{m}\) to \(0.19~\mathrm{m}\). On Path~2, it reduced maximum lateral error from \(0.24~\mathrm{m}\) to \(0.18~\mathrm{m}\), heading RMSE from \(2.70^\circ\) to \(1.58^\circ\), and maximum heading error from \(9.22^\circ\) to \(7.01^\circ\). On Path~3, lateral RMSE decreased from \(0.14~\mathrm{m}\) to \(0.11~\mathrm{m}\), while the estimated maximum absolute lateral error decreased from about \(0.4~\mathrm{m}\) to \(0.2038~\mathrm{m}\).

Table~\ref{tab:exp3_boundary_stats} reports strict exceedance and boundary contacts calculated from the unrounded fused-pose lateral-error estimates. For the full framework, the estimates showed neither strict exceedance nor samples at or beyond the corridor boundary on Paths~1 and~2. On Path~3, the full framework's estimated peak exceeded the \(0.20~\mathrm{m}\) threshold by \(0.0038~\mathrm{m}\), with \(0.91\%\) of samples and \(0.53~\mathrm{s}\) at or beyond the threshold. The base framework's estimated errors exceeded the threshold on all three paths and showed larger maximum exceedances and longer boundary times.

\begin{table}[t]
\caption{Experiment~3 lateral-corridor outcomes calculated from fused-pose estimates for the base and full frameworks on three increased-speed taught paths, with \(e_{\max}=0.20~\mathrm{m}\). Maximum strict exceedance is \(\max(0,\max_k|\varepsilon_{L,k}|-e_{\max})\); boundary percentage and time count samples satisfying \(|\varepsilon_{L,k}|\ge e_{\max}\). Exact boundary contact can therefore produce a nonzero boundary count without a positive strict exceedance.}
\label{tab:exp3_boundary_stats}
\centering
\footnotesize
\renewcommand{\arraystretch}{1.08}
\resizebox{\columnwidth}{!}{%
\begin{tabular}{@{}l l c c c@{}}
\hline
Path & Controller 
& Max. strict exceedance [m] 
& Boundary samples [\%] 
& Boundary time [s] \\
\hline
Path~1 & Full & \(0.00\) & \(0.00\) & \(0.00\) \\
Path~1 & Base & \(0.18\) & \(21.55\) & \(10.29\) \\
\hline
Path~2 & Full & \(0.00\) & \(0.00\) & \(0.00\) \\
Path~2 & Base & \(0.04\) & \(2.05\) & \(1.50\) \\
\hline
Path~3 & Full & \(0.0038\) & \(0.91\) & \(0.53\) \\
Path~3 & Base & \(\approx0.2\) & \(14.76\) & \(7.77\) \\
\hline
\end{tabular}%
}
\end{table}

\begin{figure}[t] 
\centering
\includegraphics[width=\columnwidth]{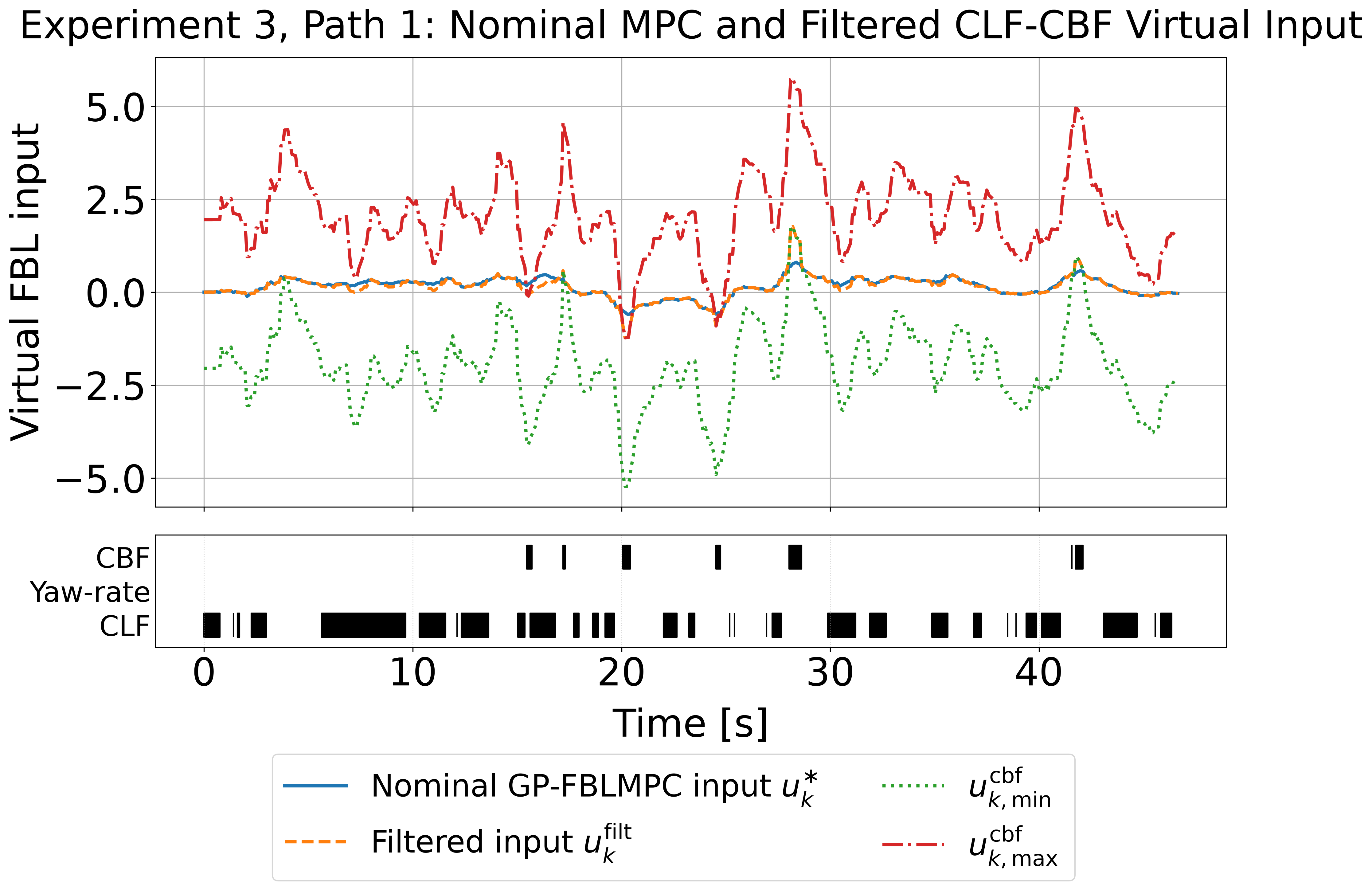}
\caption{Experiment~3 Path~1 external-filter diagnostic. The upper panel compares the nominal virtual input \(u_k^{\ast}\), filtered input \(u_k^{\mathrm{filt}}\), and state-dependent CBF interval \([u_{k,\min}^{\mathrm{cbf}},u_{k,\max}^{\mathrm{cbf}}]\). The lower strip marks updates at which the CBF interval, yaw-rate actuator interval, or soft CLF term affects the scalar filtering problem. Overlapping input traces indicate corrections below the plotted resolution.}
\label{fig:exp3_path1_cbf_input}
\end{figure}

Figure~\ref{fig:exp3_path1_cbf_input} illustrates the intervention behavior of the combined CLF-CBF scalar filter for Experiment~3, Path~1. The hard CBF condition and yaw-rate actuator limit determine the admissible interval used by the scalar optimization, while the soft CLF condition enters the objective through its penalized positive residual. Within the admissible interval, the filter balances deviation from the nominal MPC input against the CLF penalty. Consequently, \(u_k^{\mathrm{filt}}\) can be either greater or smaller than \(u_k^{\ast}\), depending on the current FBL state and active condition. The sign of the modification alone therefore does not identify which filtering condition is active.

The active-set strip shows that the soft CLF term is the most frequently active component during this trial, although many resulting corrections are too small to separate the nominal and filtered traces at the plotted resolution. The state-dependent CBF interval constrains the nominal command only during localized portions near approximately \(16\), \(20\), \(25\), \(28\), and \(42~\mathrm{s}\). No yaw-rate-bound activity is observed. The measured command modifications are therefore dominated by convergence-promoting CLF corrections, with occasional hard-CBF intervention rather than persistent actuator limitation. This diagnostic confirms that the external layer actively modifies the nominal command, but it does not isolate the filter's contribution to the system-level tracking improvement in Figure~\ref{fig:exp3_three_paths}.

\subsubsection{Sensitivity to Localization Uncertainty}
\label{subsubsec:exp3_localization_sensitivity}

The lateral tracking errors reported in
Fig.~\ref{fig:exp3_three_paths} and
Table~\ref{tab:exp3_boundary_stats} are derived from the fused localization pose.
The corresponding physical errors would require an independent position reference. In teach-and-repeat operation,
localization errors shared between teaching and
repetition may partially cancel, whereas differing
errors may bias the estimated cross-track deviation.
To quantify the sensitivity of the reported results,
we consider a hypothetical bound of
\(\delta_{\mathrm{loc}}=0.05~\mathrm{m}\) on the net
discrepancy between estimated and physical lateral
errors at each recorded sample:
\begin{equation}
\left|
\varepsilon_{L,k}^{\mathrm{phys}}
-
\varepsilon_{L,k}^{\mathrm{est}}
\right|
\leq \delta_{\mathrm{loc}}.
\label{eq:loc_sensitivity_bound}
\end{equation}
All physical-error bounds below are conditional on this hypothetical
cross-track discrepancy.

For each recorded absolute lateral error
\(a_k=|\varepsilon_{L,k}^{\mathrm{est}}|\),
the corresponding physical error is bounded by
\begin{equation}
\max(0,a_k-\delta_{\mathrm{loc}})
\leq
|\varepsilon_{L,k}^{\mathrm{phys}}|
\leq
a_k+\delta_{\mathrm{loc}}.
\label{eq:loc_lateral_bounds}
\end{equation}
For the prescribed \(\pm0.20~\mathrm{m}\) corridor,
samples with \(a_k\leq0.15~\mathrm{m}\) are
certainly within or on the physical corridor boundary,
while samples with \(a_k>0.25~\mathrm{m}\) are
certainly outside. Intermediate samples have
indeterminate physical corridor status.

We evaluated the recorded lateral-error sequences from the six
increased-speed teach-and-repeat runs, one per controller on each of
the three taught paths.
Conditional peak-error ranges were obtained by taking
the maximum of the samplewise lower and upper errors,
while RMSE ranges were computed from their respective
root-mean-square values. Lower and upper bounds on
the strict physical-exceedance percentage were
computed using the fractions of samples satisfying
\(a_k>0.25~\mathrm{m}\) and \(a_k>0.15~\mathrm{m}\),
respectively. Table~\ref{tab:exp3_loc_sensitivity} summarizes these
bounds for samples strictly outside the physical corridor. The boundary
percentage in Table~\ref{tab:exp3_boundary_stats} counts fused-pose
estimates at or beyond the threshold.

\begin{table}[t]
\caption{Experiment~3 sensitivity to an assumed
\(0.05~\mathrm{m}\) net lateral localization error.
Peak and RMSE columns show conditional physical-error
ranges. The final column bounds the percentage of
samples strictly outside the \(\pm0.20~\mathrm{m}\)
physical corridor.}
\label{tab:exp3_loc_sensitivity}
\centering
\footnotesize
\renewcommand{\arraystretch}{1.10}
\resizebox{\columnwidth}{!}{%
\begin{tabular}{@{}c l c c c@{}}
\hline
Path & Controller &
Peak [m] & RMSE [m] &
Strict exceedance [\%] \\
\hline
1 & Base & 0.333--0.433 & 0.116--0.199 &
6.90--44.61 \\
1 & Full & 0.144--0.244 & 0.046--0.123 &
0.00--6.90 \\
\hline
2 & Base & 0.190--0.290 & 0.055--0.135 &
0.00--9.13 \\
2 & Full & 0.126--0.226 & 0.053--0.136 &
0.00--6.51 \\
\hline
3 & Base & 0.355--0.455 & 0.103--0.184 &
5.83--32.62 \\
3 & Full & 0.154--0.254 & 0.065--0.154 &
0.00--12.50 \\
\hline
\end{tabular}%
}
\end{table}

The sensitivity bounds preserve the full framework's
peak-error improvement on Paths~1 and~3, since its
upper peak bound remains below the base framework's
lower bound. For Path~2, the peak-error intervals
overlap, while the RMSE intervals overlap on all
three paths. Consequently, these improvements cannot
all be guaranteed under every localization-error
realization satisfying the assumed bound.

For Path~3, the full framework's estimated peak of
\(0.2038~\mathrm{m}\) corresponds to a conditional
physical peak range of \(0.1538\)--\(0.2538~\mathrm{m}\).
The conditional strict physical-exceedance fraction ranges from
\(0\%\) to \(12.50\%\) of the recorded samples. The estimated
\(3.8~\mathrm{mm}\) exceedance therefore leaves the physical
crossing status indeterminate.

At a fixed reference waypoint, a \(5~\mathrm{cm}\) position bias along
the path normal shifts the lateral error supplied to the MPC and CLF-CBF
filter by \(5~\mathrm{cm}\), one quarter of the corridor half-width.
Depending on its sign, the bias can change the steering command or when
the nominal corridor condition requires intervention.
\hyperref[sec:localization_scope]{Section~\ref*{sec:methodology}-\ref*{sec:localization_scope}}
describes how position and heading errors enter the FBL state.
Changes in waypoint association may additionally influence reference heading,
curvature, and speed scheduling. The numerical bounds quantify the sensitivity
of the reported metrics for the recorded trajectories. Closed-loop responses
under altered localization would depend on how the controller and vehicle
respond to those errors over time.

\subsubsection{Long-distance teach-and-repeat evaluation}

The long-distance taught route in Figure~\ref{fig:snow_ice_terrain} is \(176.08~\mathrm{m}\), about \(2.3\) times the length of the longest increased-speed path. The \(0.5\text{--}1.0~\mathrm{m/s}\) range emphasizes tracking consistency over extended traversal rather than aggressive high-speed operation.

\begin{figure*}[t]
\centering
\includegraphics[width=0.98\textwidth]{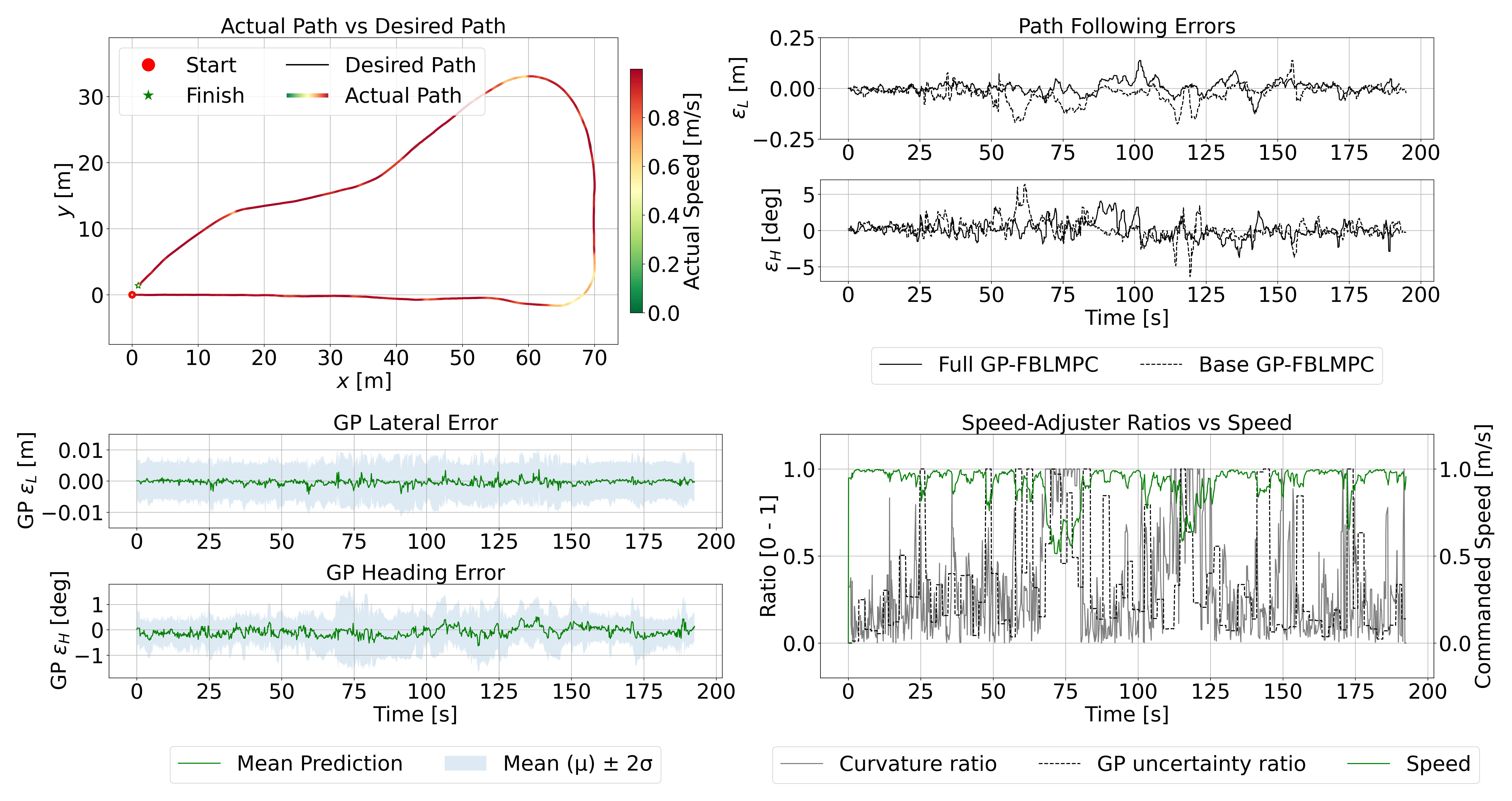}
\caption{Long-distance teach-and-repeat result on the \(176.08~\mathrm{m}\) taught path. Top left: full-framework trajectory colored by speed; top right: fused-pose-derived \(\varepsilon_L\) [m] and \(\varepsilon_H\) [deg] for the base and full frameworks. Bottom left: full-framework first-step GP-corrected predictions in the derived physical tracking-error coordinates, with transformed marginal \(\mu\pm2\sigma\) envelopes. Bottom right: \(r_{\kappa,k}\), \(r_{\sigma,k}\), and \(v_k^{\mathrm{des}}\).}
\label{fig:exp3_long_distance}
\end{figure*}

The quantitative comparison for this route is shown in \hyperref[fig:exp3_long_distance]{Figure~\ref*{fig:exp3_long_distance}}. Over the \(176.08~\mathrm{m}\) traversal, the full framework reduced lateral RMSE from \(0.05~\mathrm{m}\) to \(0.03~\mathrm{m}\), corresponding to a \(37.60\%\) reduction, and heading RMSE from \(1.32^\circ\) to \(1.14^\circ\), corresponding to a \(13.63\%\) reduction. Maximum lateral error decreased from \(0.18~\mathrm{m}\) to \(0.14~\mathrm{m}\), and maximum heading error decreased from \(6.37^\circ\) to \(4.07^\circ\), corresponding to reductions of \(21.78\%\) and \(36.10\%\), respectively.

The fused-pose lateral-error estimates for both controllers remained within the prescribed \(0.20~\mathrm{m}\) corridor during the long-distance comparison. The full framework showed a larger estimated margin to the boundary and lower estimated lateral and heading errors over the extended traversal.

\subsection{SENSITIVITY ANALYSIS OF CURVATURE AND UNCERTAINTY WEIGHTS}
\label{subsec:weight_sensitivity}

\begin{figure}[t]
\centering
\includegraphics[width=\columnwidth]{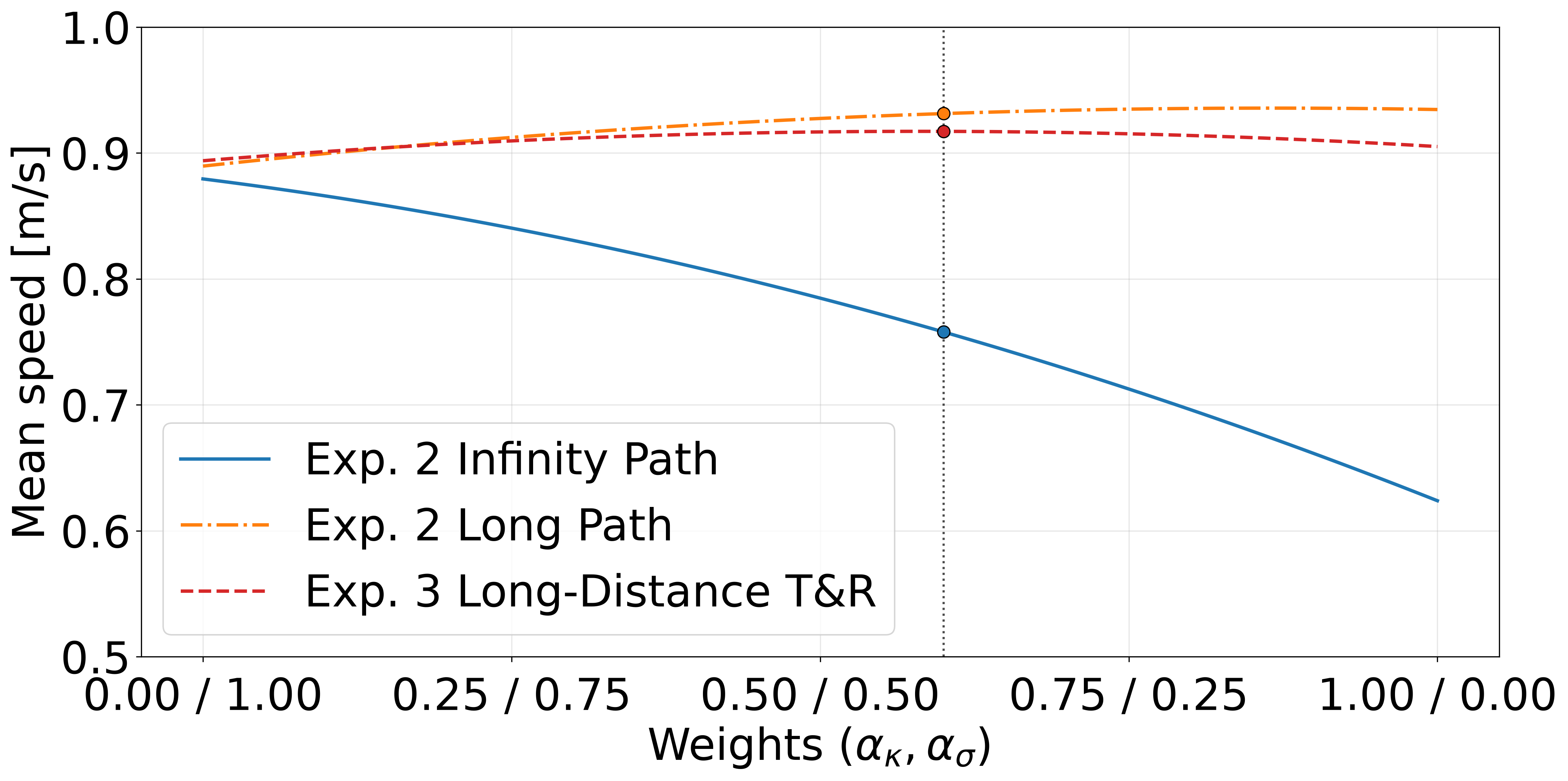}
\caption{Offline scheduler-output sensitivity of mean desired speed to complementary curvature and uncertainty weights, \(\alpha_\kappa+\alpha_\sigma=1\), on the Experiment~2 infinity and long paths and the Experiment~3 long-distance path. The vertical dotted line and markers identify the implemented pair \((\alpha_\kappa,\alpha_\sigma)=(0.6,0.4)\); all other scheduler settings are fixed. This replay does not measure closed-loop tracking sensitivity or establish weight optimality.}
\label{fig:speed_adjuster_weight_sensitivity}
\end{figure}

Figure~\ref{fig:speed_adjuster_weight_sensitivity} reports an offline sensitivity analysis of the scheduler output, not a factorial field experiment. The implemented weights retain contributions from both direct path geometry and learned-model confidence. Slightly greater emphasis is assigned to curvature because it is directly observable, path dependent, and independent of GP training quality, thereby providing a consistent indication of geometrically demanding segments. Curvature alone, however, cannot capture changes in terrain response or regions where the learned residual model has lower confidence. Retaining a substantial uncertainty weight allows the scheduler to reduce speed in such regions even when local curvature is moderate.

The plot also shows that using either quantity alone changes the path-dependent speed distribution. With \(\alpha_\kappa=1\) and \(\alpha_\sigma=0\), the mean desired speed on the highly curved infinity path decreases substantially, while the predominantly low-curvature long paths remain close to the upper limit. Conversely, using only propagated uncertainty reduces the influence of known geometry and produces more similar mean speeds across paths with different curvature characteristics. The tested values \(\alpha_\kappa=0.6\) and \(\alpha_\sigma=0.4\) therefore preserve sensitivity to path geometry while allowing model confidence to affect the command. Because tracking errors were not reported across these weight settings, the figure does not establish robustness or optimality of the selected pair.

\subsection{EVIDENCE AND COMPARISON SCOPE}
\label{subsec:evidence_scope}

The experimental program is a staged ablation rather than a same-path full-factorial study. Experiment~1 isolates the uncertainty term on predefined paths, and Experiment~2 isolates speed scheduling while holding the uncertainty-aware steering formulation fixed. Experiment~3 compares the base and complete hierarchies on taught paths, but the complete hierarchy adds the uncertainty objective, speed scheduler, and combined CLF-CBF filter simultaneously. Therefore, the Experiment~3 difference cannot be attributed quantitatively to any one component, nor does it establish interaction effects among components.

The selected comparisons were intended to isolate changes relative to the previously deployed GP-FBLMPC controller, not to establish superiority over all contemporary path-following methods. Regulated pure pursuit and curvature-only scheduling are relevant low-complexity alternatives, while nonlinear constrained MPC, robust MPC, and cautious or chance-constrained GP-MPC provide stronger horizon-level alternatives \cite{macenski2023regulated,hewing2019cautious,lahr2023zeroorder,prajapat2024safe}. These external alternatives were not implemented on the same robot and field days, so numerical superiority over them is not claimed. A direct constrained-MPC comparison would additionally require matched models, constraints, warm starts, solver tolerances, and computing hardware for the tracking and runtime results to be interpretable.

The study also does not include an abrupt, instrumented friction transition, repeated extreme continuous turns, roll-stability measurements, or an open standard path dataset. A path-only public dataset would not reproduce the platform-specific snow/ice residual dynamics needed to evaluate the learned controller. A controlled simulation study was also not included because a credible simulator would require a separately identified model of the platform-specific snow/ice residual and uncertainty process; a low-fidelity friction perturbation would not validate the learned uncertainty used here. These omissions limit generalization: the evidence supports the tested platform, paths, speeds, and snow-and-ice conditions, rather than arbitrary low-traction terrain or vehicle-stability protection.

To assess whether the five-run lateral-error differences in Tables~\ref{tab:exp1_results} and~\ref{tab:exp2_results} are sensitive to individual traversals, we bounded the change in each group mean after omitting one traversal. For any group of five with mean \(\bar{x}\) and standard deviation \(s\), an observation satisfies \(|x_i-\bar{x}|\leq 2s\). The bound follows by applying the Cauchy--Schwarz inequality to the other four deviations, which sum to \(-(x_i-\bar{x})\). It holds with either the sample or population standard deviation. Omitting that observation changes the mean by \(|x_i-\bar{x}|/4\leq s/2\). For each path and metric, subtracting half the sum of the group standard deviations from the baseline-minus-treatment mean difference therefore gives a lower bound after omitting any one run per group. To allow for two-decimal rounding in the tables, we reduce the reported mean difference by \(0.01~\mathrm{m}\) and increase each reported standard deviation by \(0.005~\mathrm{m}\) before computing the bound.

The lower bound is positive for peak lateral error on the Experiment~1 infinity path (at least \(0.03~\mathrm{m}\)) and on both Experiment~2 paths (at least \(0.02~\mathrm{m}\) on the infinity path and \(0.14~\mathrm{m}\) on the long path), and for lateral RMSE on the Experiment~2 infinity path (at least \(0.01~\mathrm{m}\)). The remaining lateral contrasts are inconclusive under this conservative check. This is a sensitivity calculation for the observed traversals. Statistical inference over a broader distribution of field conditions would require more independent repetitions. The Experiment~3 comparisons give system-level evidence across the tested routes, and the extended-route comparison characterizes tracking over distance.

Together, the field tests show three outcomes under the tested snow-and-ice conditions. At a fixed \(1.0~\mathrm{m/s}\) command, adding propagated GP covariance to the steering objective reduced mean lateral and heading errors on both predefined paths. With that steering formulation fixed, scheduling improved tracking at comparable mean commanded speeds, including a reduction in mean peak lateral error from \(0.39\) to \(0.13~\mathrm{m}\) on the long path. On the taught routes, the full hierarchy showed smaller estimated lateral excursions, with a residual estimated exceedance of \(3.8~\mathrm{mm}\) on Path~3.

\subsection{COMPUTATIONAL PERFORMANCE}
\label{subsec:experiment_discussion}

We measured the elapsed time of each end-to-end controller update on the NVIDIA Jetson AGX Orin during field operation. For each controller configuration and path, we pooled the available update-time samples before calculating the reported statistics. Let \(t_i\) denote the computation time of the \(i\)-th controller update in milliseconds, and let \(N\) denote the number of recorded updates in the corresponding group. The mean computation time is defined as

\begin{equation}
\bar{t}
=
\frac{1}{N}
\sum_{i=1}^{N} t_i ,
\label{eq:computation_time_mean}
\end{equation}
and the sample standard deviation is
\begin{equation}
s_t
=
\sqrt{
\frac{1}{N-1}
\sum_{i=1}^{N}
\left(
t_i-\bar{t}
\right)^2
}.
\label{eq:computation_time_std}
\end{equation}
The maximum observed computation time is given by
\begin{equation}
t_{\max}
=
\max_{1\leq i\leq N} t_i .
\label{eq:computation_time_max}
\end{equation}
Since the controller operates at \(10~\mathrm{Hz}\), the available control period is
\(T_c=100~\mathrm{ms}\). The percentage of controller updates that strictly exceed this period is computed as
\begin{equation}
p_{>T_c}
=
\frac{100}{N}
\sum_{i=1}^{N}
\mathbb{I}
\left(
t_i>T_c
\right),
\label{eq:computation_time_exceedance}
\end{equation}
where \(\mathbb{I}(\cdot)\) is the indicator function. The quantities
\(\bar{t}\), \(s_t\), \(t_{\max}\), and \(p_{>T_c}\) characterize the average computational demand, update-time variability, worst observed computation time, and empirical control-period exceedance rate, respectively.

The resulting onboard computation-time statistics are summarized in
\hyperref[tab:computation_time]{Table~\ref*{tab:computation_time}}. The mean-only and base configurations remain well below the \(100~\mathrm{ms}\) period on average, whereas the uncertainty-aware, speed-adjusted, and full configurations have higher means and greater variability. The added cost arises mainly from GP variance and derivative evaluation, covariance propagation, trace-gradient accumulation, and, for scheduled configurations, horizon-level curvature and uncertainty evaluation. The maximum time and period-exceedance rate are more informative than the mean alone because they expose occasional and sustained overruns.
For the increased-speed full framework, the mean onboard update time was \(79.87~\mathrm{ms}\), and \(11.14\%\) of updates exceeded the \(100~\mathrm{ms}\) period of the nominal \(10~\mathrm{Hz}\) control loop (Table~\ref{tab:computation_time}). The speed-adjusted infinity-path configuration had an overrun rate of \(18.13\%\). These overruns preclude a hard real-time claim at \(10~\mathrm{Hz}\).

\begin{table}[t]
\caption{End-to-end onboard controller update times pooled by experiment, path, and controller configuration. The table reports the mean, sample standard deviation, maximum, and percentage of updates strictly exceeding the \(100~\mathrm{ms}\) period of the nominal \(10~\mathrm{Hz}\) control loop.}
\label{tab:computation_time}
\centering
\footnotesize
\renewcommand{\arraystretch}{1.08}
\resizebox{\columnwidth}{!}{%
\begin{tabular}{@{}l l c c c c@{}}
\hline
Experiment
&
Controller configuration
&
\shortstack{Mean\\{[ms]}}
&
\shortstack{Std.\\{[ms]}}
&
\shortstack{Max.\\{[ms]}}
&
\shortstack{\(>100~\mathrm{ms}\)\\{[\%]}}
\\
\hline
Exp.~1 Infinity
&
\(J_k^{\mathrm{base}}\)
&
\(16.64\)
&
\(4.55\)
&
\(24.57\)
&
\(0.00\)
\\
Exp.~1 Infinity
&
\(J_k^{\mathrm{tot}}\)
&
\(80.11\)
&
\(20.92\)
&
\(287.65\)
&
\(7.18\)
\\
Exp.~1 Long
&
\(J_k^{\mathrm{base}}\)
&
\(15.09\)
&
\(5.18\)
&
\(24.56\)
&
\(0.00\)
\\
Exp.~1 Long
&
\(J_k^{\mathrm{tot}}\)
&
\(72.60\)
&
\(22.28\)
&
\(334.90\)
&
\(5.57\)
\\
\hline
Exp.~2 Infinity
&
Constant speed
&
\(84.00\)
&
\(17.87\)
&
\(275.72\)
&
\(8.81\)
\\
Exp.~2 Infinity
&
Speed adjusted
&
\(89.58\)
&
\(32.95\)
&
\(496.13\)
&
\(18.13\)
\\
Exp.~2 Long
&
Constant speed
&
\(70.54\)
&
\(18.80\)
&
\(280.84\)
&
\(3.73\)
\\
Exp.~2 Long
&
Speed adjusted
&
\(74.88\)
&
\(19.05\)
&
\(290.68\)
&
\(6.25\)
\\
\hline
Exp.~3 increased-speed T\&R
&
Base framework
&
\(13.07\)
&
\(3.85\)
&
\(22.32\)
&
\(0.00\)
\\
Exp.~3 increased-speed T\&R
&
Full framework
&
\(79.87\)
&
\(21.75\)
&
\(289.41\)
&
\(11.14\)
\\
Exp.~3 long-distance T\&R
&
Base framework
&
\(12.50\)
&
\(3.82\)
&
\(24.19\)
&
\(0.00\)
\\
Exp.~3 long-distance T\&R
&
Full framework
&
\(70.01\)
&
\(14.27\)
&
\(229.47\)
&
\(2.18\)
\\
\hline
\end{tabular}%
}
\end{table}

\begin{figure}[t]
\centering
\includegraphics[width=\columnwidth]{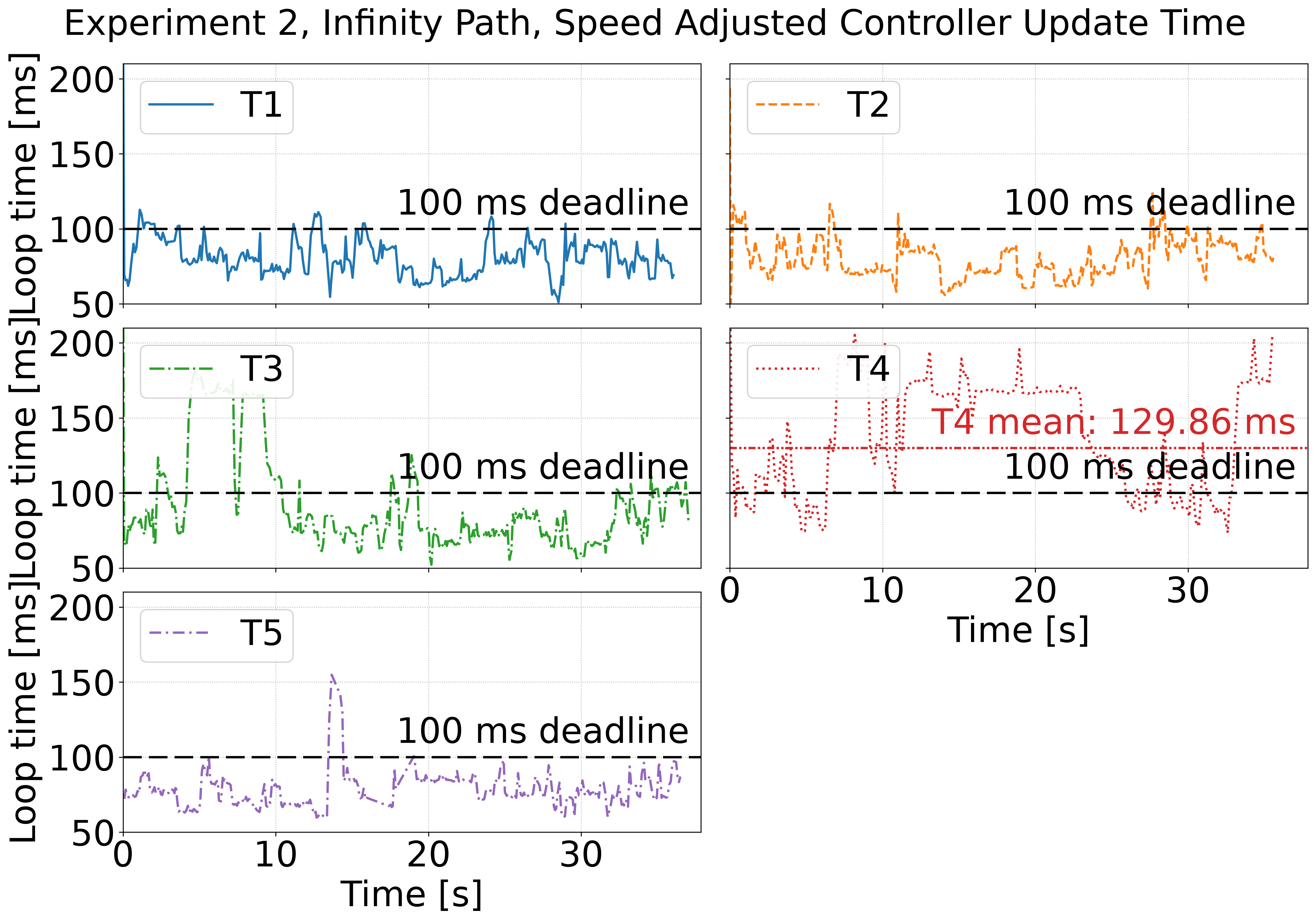}
\caption{Per-update computation times for the five Experiment~2 speed-adjusted infinity-path runs. Colored traces denote Trials~1--5, and the black dash-dotted line marks the \(100~\mathrm{ms}\) control period. The annotated horizontal line is the \(129.86~\mathrm{ms}\) mean of Trial~4, which contains sustained overruns; all five trials are retained in the pooled statistics of Table~\ref{tab:computation_time}.}
\label{fig:exp2_infinity_timing_trials}
\end{figure}

The trial-level timing results in
\hyperref[fig:exp2_infinity_timing_trials]{Figure~\ref*{fig:exp2_infinity_timing_trials}}
show that the comparatively high variability and deadline-exceedance rate reported for the speed-adjusted infinity-path configuration are strongly influenced by Trial~4. Unlike the other four trials, Trial~4 contains several sustained intervals above the \(100~\mathrm{ms}\) deadline and has a mean update time of \(129.86~\mathrm{ms}\). We treat Trial~4 as an observed high-latency run, not as an excludable outlier, because no predeclared exclusion criterion or diagnosed hardware/software fault is available. It is retained in all pooled statistics. The result shows that run-dependent slowdowns can materially affect timing reliability even when the pooled mean remains below the nominal period. When a control update exceeds \(100~\mathrm{ms}\), the controller completes the ongoing computation and publishes the newly computed command late; no controller-level fallback command is invoked during the overrun.

\section{CONCLUSION}
\label{sec:conclusion}

This paper developed and field-evaluated an uncertainty-aware learning-based MPC hierarchy for field-robot path following on snow and ice. The principal technical contribution is an extension of GP-FBLMPC that propagates GP-induced prediction covariance over the horizon and incorporates it into the objective through a frozen-trajectory trace-gradient correction. This formulation introduces uncertainty awareness while preserving the closed-form nominal GP-FBLMPC update. Combined with curvature- and uncertainty-based speed scheduling and an external one-step CLF-CBF command filter, the hierarchy adapts the nominal steering decision, forward speed, and applied command within a computationally modular architecture.

The staged outdoor experiments provide complementary evidence for the proposed mechanisms. In the five-run predefined-path comparisons, the uncertainty-aware objective reduced lateral and heading RMSE and maximum absolute errors by \(5.7\%\)--\(29.7\%\) relative to mean-only GP-FBLMPC. At comparable mean commanded speeds, speed scheduling reduced the same metrics by \(30.3\%\)--\(66.7\%\) relative to constant-speed operation. In system-level comparisons on three taught paths, the fused-pose estimates for the full framework showed no strict corridor exceedance on Paths~1 and~2 and a maximum exceedance of \(3.8~\mathrm{mm}\) on Path~3. The full framework also produced lower estimated lateral and heading RMSE and maximum absolute errors over the \(176.08~\mathrm{m}\) route. Under the hypothetical \(0.05~\mathrm{m}\) bound on the net cross-track discrepancy in the localization sensitivity analysis (Table~\ref{tab:exp3_loc_sensitivity}), the full framework retained a lower peak lateral error on Paths~1 and~3. The physical corridor status at its Path~3 peak remained indeterminate under that bound. Experiments~1 and~2 isolate the uncertainty objective and speed scheduler, respectively, whereas Experiment~3 evaluates the integrated hierarchy and does not attribute its improvement to an individual component. The evidence therefore supports the proposed design for the tested robot, paths, speeds, and snow-and-ice conditions, but does not establish superiority over untested contemporary controllers or generalization to other platforms and terrain classes.

The modular architecture entails several limitations. Filtering the first nominal MPC action changes the solution of the unconstrained horizon problem, so joint horizon optimality and recursive feasibility are not claimed. The CLF-CBF layer provides only nominal one-step lateral-corridor regulation when the CBF and actuator intervals intersect. It does not directly constrain heading error and is not a robust physical safety certificate. The propagated covariance represents GP-induced model uncertainty only; localization uncertainty and conditional cross-covariance between the two scalar GP outputs are omitted. Moreover, the weight replay characterizes scheduler output rather than closed-loop tracking sensitivity. The measured computation times also show that the nominal \(10~\mathrm{Hz}\) implementation is soft real-time, with configuration- and run-dependent deadline overruns.

Future work will compare the hierarchy with directly constrained MPC and representative geometric baselines under matched models, constraints, hardware, and operating conditions. Further developments will incorporate heading and localization uncertainty into the corridor formulation, examine coupled residual models when cross-output dependence is significant, and evaluate abrupt instrumented friction transitions, additional terrain classes, and other robotic platforms. Calibrated sparse, online-sequential, and domain-adaptive GP models will also be investigated to reduce computational demand and improve adaptation without unbounded model growth.

\section*{ACKNOWLEDGMENT}
This work was supported in part by Research Manitoba through a 2025 New Investigator Operating Grant and in part by the Natural Sciences and Engineering Research Council of Canada (NSERC) through a Discovery Grant.

\section*{CONFLICT OF INTEREST}
The authors declare that they have no conflicts of interest to disclose.

\bibliographystyle{IEEEtran}
\bibliography{bibliography}

\end{document}